\documentclass[10pt,a4paper,logo]{paper}

\usepackage[all]{hypcap}
\usepackage[authoryear, round]{natbib}

\usepackage{nicefrac}       % compact symbols for 1/2, etc.
\usepackage{multirow}
\usepackage{amsmath, amssymb}
\usepackage{algorithm}
\usepackage{algpseudocode}
\usepackage[capitalize]{cleveref}
\usepackage{lipsum}
\usepackage{wrapfig}
\usepackage{subcaption}
\usepackage{makecell}
\usepackage{adjustbox}
\usepackage[many]{tcolorbox}

\makeatletter
\@namedef{ver@everyshi.sty}{}
\makeatother

\definecolor{title_blue}{HTML}{204899}
\definecolor{cite_blue}{HTML}{044dc1}
\definecolor{cite_purple}{HTML}{7406a7}
\hypersetup{
    colorlinks = true,
    citecolor = {cite_blue},
    linkcolor = {cite_purple},
    urlcolor = {cite_purple},
}

\newtcolorbox{promptbox}[1]{
    colback=gray!5!white,
    colframe=gray!60!black,
    fonttitle=\bfseries,
    coltitle=white,
    boxrule=0.5pt,
    arc=3pt,
    left=6pt, right=6pt, top=6pt, bottom=6pt,
    breakable,
    title=#1
}

\definecolor{cadmiumgreen}{rgb}{0.0, 0.42, 0.24}
\definecolor{cornellred}{rgb}{0.7, 0.11, 0.11}
\definecolor{Gray}{gray}{0.9}

\newenvironment{ack}{\section*{Acknowledgments}}{}

\makeatletter
\renewcommand\footnoterule{%
  \kern 15\p@
  \hrule \@width 2in \kern 2.6\p@
  \vspace{4pt}
}
\makeatother

\title{DoG: Sniffing Out Overconfidence in LLM Agents via Post-hoc Trajectory Restructuring}

\reportnumber{}

\author{Hyunjun Jeon\textsuperscript{*}}
\author{Dongha Lim\textsuperscript{*}}
\author{Kunwoong Kim}
\author{Daewon Choi}
\author{Jinwoo Shin}

\affil{Korea Advanced Institute of Science and Technology (KAIST)}

\correspondingauthor{Correspondence to: \texttt{\{hyunjunian, dongha.lim, kunwoong.kim, daeone0920, jinwoos\}@kaist.ac.kr}.}

\usepackage{etoolbox}
\pretocmd{\section}{\Needspace{8\baselineskip}}{}{}
\pretocmd{\subsection}{\Needspace{6\baselineskip}}{}{}
\pretocmd{\subsubsection}{\Needspace{5\baselineskip}}{}{}
\pretocmd{\paragraph}{\Needspace{4\baselineskip}}{}{}

\begin{abstract}
    The overconfidence of Large Language Model (LLM) agents poses a critical challenge to their reliable deployment for complex, high-stakes tasks. Current confidence estimation methods predominantly treat agent execution as a flat, time-ordered sequence.
    This oversimplification fundamentally fails to capture the complex logical dependencies, branching paths, error propagation, and tool interactions inherent in agentic reasoning.
    To address this, we introduce \textbf{DAG of Grounds (DoG)}, a novel method for agent confidence estimation via post-hoc trajectory restructuring.
    By transforming linear trajectories into Directed Acyclic Graphs (DAGs), DoG explicitly maps the grounding of an agent's final answer to its intermediate reasoning steps and tool outputs.
    We evaluate DoG on three benchmarks (GAIA, GPQA, and HLE), which involve long-horizon reasoning and iterative tool use. 
    DoG outperforms existing calibration methods designed for general LLM outputs, performs comparably to or better than methods specifically designed for agent trajectories, and remains well calibrated across different LLM backbones and tool settings when its calibrator is fit on each. Without refitting, its ranking of trajectories also transfers across benchmarks, backbones, and tool settings.
    Furthermore, we release an interactive diagnostic tool that offers interpretability for analyzing opaque failure modes.
    Together, these contributions establish a structured, graph-based paradigm for confidence estimation that ``sniffs out'' overconfidence in autonomous systems.
\end{abstract}

\begin{document}
\raggedbottom

\maketitle

\section{Introduction}
\label{sec:intro}

\begin{figure}[ht]
    \centering
    \includegraphics[width=\linewidth]{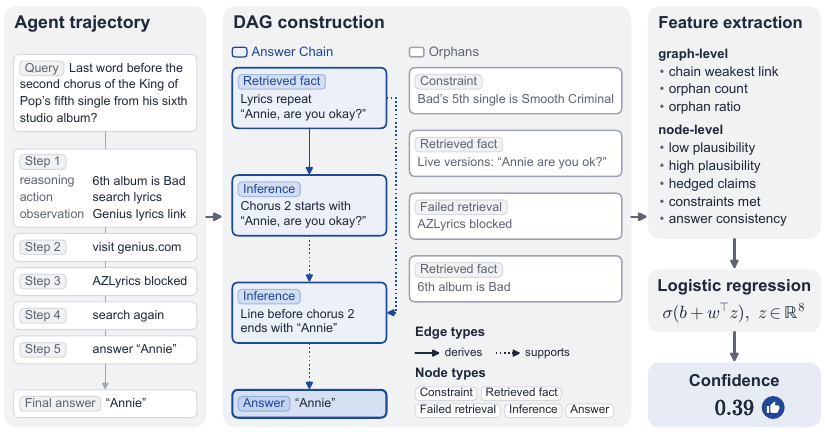}
    \caption{Overview of DoG on a real GAIA trajectory of GPT-5.4-nano with a wrong answer. DAG construction makes one post-hoc call to the same LLM to turn the trajectory into a DAG of grounds; the answer rests on the Answer Chain (blue), while the premises that identify the song are orphans (gray). Then, without any LLM call, a 9-parameter logistic regression on eight features extracted from the DAG gives an out-of-fold confidence of only 0.39. All contents are real; texts are shortened.}
    \label{fig:overview}
    \vskip -0.15in
\end{figure}

Large Language Models (LLMs) are increasingly used as autonomous agents that plan, call external tools, and complete multi-step tasks \citep{yao2023react, schick2023toolformer, mialon2024gaia}.
A central issue for these agents is \textit{overconfidence}: agents often report high confidence on incorrect or logically flawed answers, and this miscalibration is observed even in recent frontier models \citep{barkan2026do}. Yet existing calibration techniques developed for static LLM responses, such as Verbalized Confidence, self-consistency, and token-level log-probability aggregation~\citep{lin2022teaching, kadavath2022languagemodelsmostlyknow, tian2023just, kuhn2023semantic, Farquhar2024DetectingHI, xiong2024can}, face fundamental difficulties when applied to agents.
As they are designed for short, single-turn outputs, they fail to account for the multi-step trial-and-error process induced by tool calls and noisy intermediate observations \citep{han-etal-2024-towards, kirchhof2025position, xuan2026confidencedichotomyanalyzingmitigating}.
Moreover, sampling-based methods such as self-consistency are impractical in such setting, as each trajectory involves numerous tool calls and incurs substantial API costs, making repeated sampling prohibitively expensive.

In response to these limitations, a recent line of work has introduced agent-specific calibration techniques that estimate confidence by analyzing the trajectory itself~\citep{oh2026uncertainty}.
Despite this progress, two structural gaps persist across these methods.
First, most rely on direct access to token-level log-probabilities from the underlying model, or invoke an additional external embedding model to score trajectory components \citep{tayebati2026tracertrajectoryriskaggregation, zhang2026agenticconfidencecalibration, zhao-etal-2025-uncertainty}.
As a result, such requirements render them inapplicable to the increasingly dominant class of black-box commercial agents and incur extra latency and inference cost.
Second, they treat the trajectory as a purely linear sequence ordered by time \citep{tayebati2026tracertrajectoryriskaggregation, zhang2026agenticconfidencecalibration, zhao-etal-2025-uncertainty}.
In practice, however, real agent behavior often involves branching, retries, error correction, and exploratory detours; a flat sequential view cannot distinguish steps that genuinely contributed to the final answer from those that did not.
As a result, the confidence of pivotal steps is diluted by irrelevant noise, and the contribution signal, arguably the most informative cue for calibration, is lost.

We observe that an agent's reasoning is inherently graph-structured rather than linear.
Recent work on structured reasoning, including Tree of Thoughts~\citep{yao2023tree}, Graph of Thoughts~\citep{Besta_2024}, and DAG-based formulations of chain-of-thought~\citep{zhang2026dagmath}, has shown that exposing the non-linear structure of an LLM's thought process is essential for understanding how a model reaches its answer.
The same holds for agentic execution, where tool calls selectively depend on prior steps and unproductive branches are discarded without contributing to the final answer. A linear trajectory can thus be retrospectively restructured into a DAG that captures these dependencies. The agent's own model is a natural choice here, since it needs no extra model, while other LLMs can also perform it (Appendix~\ref{app:dag_fidelity}).

Building on this insight, we propose \textbf{DAG of Grounds (DoG)}, a post-hoc calibration framework in which the agent's own model reflects on its completed trajectory in a single extra call to restructure it into a DAG and estimates confidence from this graph. Given a finished trajectory, DoG prompts this model to recover its underlying grounding structure as a DAG whose nodes are discrete grounds (pieces of evidence or intermediate conclusions produced during execution) and whose edges encode logical dependencies among them. 
Confidence is then estimated from two complementary types of signals: (i) node-level features that capture the reliability of each individual ground, and (ii) graph-level features that capture how these grounds combine to support the final answer [Section~\ref{sec:method}]. 
By explicitly modeling inter-step dependencies and the contribution path to the answer, DoG addresses the limitations of linear trajectory representations. Because it operates entirely on the completed trajectory using the agent's own outputs, DoG requires no additional rollouts, no fine-tuning of the base LLM, and no white-box access. This makes it directly applicable to black-box models and pluggable into any agent framework as a post-hoc calibrator with only small computational overhead [Appendix~\ref{app:cost_analysis}]. It leaves the agent loop unchanged, and only its 9-parameter calibrator is fit, on labeled trajectories from the target setting (Section~\ref{sec:method:calibration}).
Our main contributions are:

\begin{enumerate}
    \item \textbf{Trajectory restructuring confidence estimation framework.} We propose DoG, a novel calibration framework in which an agent autonomously restructures its own reasoning trajectory into a DAG to estimate its confidence [Section~\ref{sec:method}].
    This framework simultaneously addresses two longstanding limitations: (i) existing approaches that treat trajectories as linear sequences, failing to capture the differential contributions of individual steps, and (ii) methods that rely on log-probability access or external embedding models, rendering them inapplicable to black-box language models.

    \item \textbf{Comprehensive calibration evaluation.}
    We empirically demonstrate that our proposed method outperforms existing calibration baselines across three benchmarks. Furthermore, we quantitatively analyze the contribution of each DAG-derived feature to overall calibration performance and, finally, demonstrate that DoG stays calibrated across a wide range of agent environments when fit in each of them, and that its ranking transfers across them without refitting [Section~\ref{sec:experiments}].

    \item \textbf{Test-time scaling application and open-source interactive diagnostic tool.} We show that the estimated confidence scores can be effectively leveraged for test-time scaling, improving the agent's final answer accuracy over plain majority voting when they are used to weight the votes of multiple rollouts [Section~\ref{sec:experiments:application}].
    In addition, we release an open-source interactive diagnostic tool that allows users to visualize and explore the process of DAG trajectory construction and confidence estimation [Appendix~\ref{app:playground}].
\end{enumerate}

\section{Related work}
\label{sec:related}

\paragraph{Confidence calibration for static LLMs.}
Confidence calibration for LLMs has been studied widely in the context of AI safety. Existing approaches for static, single-turn LLMs fall into three categories: logit-based methods that extract probabilities from the model's output distribution~\citep{guo2017calibration, jiang-etal-2021-know}, consistency-based methods that measure agreement across multiple sampled generations~\citep{wang2023selfconsistency, kuhn2023semantic, Farquhar2024DetectingHI}, and verbalization-based methods that prompt the LLM to state its certainty~\citep{lin2022teaching, tian2023just}.
Although logit-based methods are conceptually direct, the internal probabilities of RLHF-tuned models are often miscalibrated and can exacerbate overconfidence~\citep{kadavath2022languagemodelsmostlyknow}. 
More broadly, these methods are designed to calibrate a single static output rather than the long-horizon process through which an agent produces its final answer. 
As a result, they do not transfer well to agentic settings, where answers emerge from iterative tool use, noisy intermediate observations, and dynamic environmental feedback. 
This limitation is especially pronounced for consistency-based methods, since repeated rollouts of full agent trajectories can be expensive and may trigger real-world side effects.

\paragraph{Confidence calibration in agents.}
A line of recent works estimates the reliability of LLM agents by analyzing their execution trajectories. SAUP~\citep{zhao-etal-2025-uncertainty} and UProp~\citep{duan2026uprop} propagate step-level uncertainty along the trajectory, weight each step by a learned situation-awareness factor, and accumulate a single scalar across the trace. TRACER~\citep{tayebati2026tracertrajectoryriskaggregation} combines content-aware surprisal with behavioral signals such as repetition and action-observation mismatch, and aggregates them via a tail-focused risk functional.
HTC~\citep{zhang2026agenticconfidencecalibration} skips per-step modeling and extracts a fixed-dimensional process-level feature vector from the full execution, then passes it to a lightweight calibrator.
A separate line calibrates specific components rather than full trajectories: MICE-for-CATs~\citep{DBLP:journals/corr/abs-2504-20168} scores individual tool calls from model-internal features, and the Confidence Dichotomy~\citep{xuan2026confidencedichotomyanalyzingmitigating} separates evidence-providing tools from verification tools for calibration fine-tuning.
Across this literature, trajectories are treated as temporal streams, without explicitly modeling the dependencies among steps.

\paragraph{Graph-based reasoning and confidence estimation.}
Representing LLM reasoning as a graph rather than a linear chain has been studied outside of confidence estimation. 
Tree of Thoughts~\citep{yao2023tree} and Graph of Thoughts~\citep{Besta_2024} construct branching structures during generation to improve task accuracy, DAG-Math~\citep{zhang2026dagmath} models chain-of-thought as a stochastic process over DAGs to study rule-consistency, and self-reflection methods such as Reflexion~\citep{shinn2023reflexion} analyze completed traces to produce corrective feedback. A few recent works extend this view to uncertainty quantification. Graph Uncertainty~\citep{jiang2024graphbased} uses centrality on a bipartite claim-response graph built from many sampled long-form generations, and All Roads Lead to Rome~\citep{zhang-etal-2025-roads} applies Katz centrality and path-convergence scoring to a directed graph that aggregates multiple sampled reasoning chains for math and logic tasks.
Topo-UQ~\citep{da2025understanding} computes pairwise graph-edit distance between reasoning topologies elicited from multiple explanations, and EDTR~\citep{more2026optimizing} extracts topological risk features from the distribution of multiple chain-of-thought paths.
However, these methods generally rely on multiple sampled generations, explanations, or reasoning paths, making them expensive and potentially unsafe in agent settings. 
DoG instead builds its graph from a single recorded trajectory, without extra rollouts or changes to the execution loop.

\section{Method: DAG of Grounds (DoG)}
\label{sec:method}

\subsection{Problem formulation: Post-hoc calibration for black-box agents}
\label{subsec:problem_formulation}

\paragraph{Black-box LLM agent and its trajectory.}
We consider a black-box LLM $\mathcal{M}$, accessible only through an API and with no access to internal token logits or hidden states.
Given an input query $x$, the LLM agent solves the task by interacting with an external environment through a sequence of reasoning and tool use steps.
Following standard agentic frameworks such as ReAct~\citep{yao2023react}, we write the execution trajectory as $\tau = (s_1, s_2, \dots, s_T)$, where $T$ is the number of steps until the agent terminates.
Each step $s_t = (r_t, a_t, o_t)$ is a triplet of reasoning $r_t$ (\textit{Thought}), tool call $a_t$ (\textit{Action}), and tool output $o_t$ (\textit{Observation}).
The agent then produces a final answer $y = \mathcal{M}(x, \tau)$.

\paragraph{Post-hoc confidence calibration.}
The objective of confidence calibration is to estimate a score $c \in [0, 1]$ for the final answer $y$ such that $c$ approximates the probability that $y$ matches the ground-truth answer $y^*$.
Formally, a perfectly calibrated estimator satisfies $\mathbb{P}(y = y^* \mid c = p) = p$ for all $p \in [0, 1]$.
We focus on the post-hoc setting, in which $c$ is assigned after $y$ has been produced, without modifying $\mathcal{M}$, its decoding procedure, or the trajectory generation process.

For proprietary black-box LLMs, white-box signals such as token-level sequence likelihoods $\prod_{t} \mathbb{P}(y_t \mid y_{<t}, x, \tau)$~\citep{guo2017calibration} and internal self-evaluation probabilities~\citep{kadavath2022languagemodelsmostlyknow} are not accessible.
Therefore, a black-box estimator $f$ should operate merely on text, as $f(x, \tau, y) \rightarrow c$.

\subsection{DAG construction from trajectory}
\label{sec:method:construction}

DoG operates as a two-stage pipeline: Stage~1 [Section~\ref{sec:method:construction}] reorganizes $\tau$ into a structured DAG via a single LLM call, and Stage~2 [Section~\ref{sec:method:calibration}] reduces the DAG to a scalar with no further LLM calls.
The complete end-to-end pseudocode of the DoG framework is provided in Appendix~\ref{app:pseudocode}.

After the agent produces its final answer $y$, the same LLM is invoked once more in a separate post-hoc call to reconstruct the grounding structure $\mathcal{G}$ from the completed execution record $(x, \tau, y)$. 
This call is isolated from the original tool-using rollout: it only reads the completed record, with no additional tool calls or interaction with the external environment. 
Within this post-hoc call, the model is instructed to identify the grounds that support the final answer and their logical dependencies, while also enumerating plausible alternative answers to reduce post-hoc anchoring on the agent's own answer. 
Appendix~\ref{app:prompts} gives the prompt, and Appendix~\ref{app:dag_fidelity} validates the resulting DAGs.

\paragraph{Taxonomy of nodes and edges.}
We define five node types based on the role each piece of evidence takes in the trajectory.
The node set $\mathcal{V}$ is partitioned as follows:
\begin{itemize}
    \item \textbf{Constraint.} Sub-questions or requirements extracted from the input query. These are the root nodes of the graph and form $\mathcal{V}_{C}$.
    \item \textbf{Retrieved Fact.} Observations produced by successful tool calls that return useful information, denoted by $\mathcal{V}_{RF}$.
    \item \textbf{Failed Retrieval.} Tool calls that return empty, erroneous, or irrelevant observations (e.g., 404 errors, paywalls). We keep these as $\mathcal{V}_{FR}$ to retain failure signals for calibration.
    \item \textbf{Inference.} Logical claims drawn from the agent's reasoning steps, without new external evidence, denoted by $\mathcal{V}_{I}$.
    \item \textbf{Answer.} The unique terminal node $v_a$ representing the final answer $y$, giving $\mathcal{V}_{A} = \{v_{a}\}$.
\end{itemize}

Formally, $\mathcal{V} = \mathcal{V}_{C} \cup \mathcal{V}_{RF} \cup \mathcal{V}_{FR} \cup \mathcal{V}_{I} \cup \mathcal{V}_{A}$.
For nodes $u, v \in \mathcal{V}$, a directed edge $e_{u \rightarrow v} \in \mathcal{E}$ represents a relationship between $u$ and $v$, drawn from three edge types:

\begin{itemize}
    \item \textbf{Supports.} Node $u$ provides evidence confirming node $v$.
    \item \textbf{Refutes.} Node $u$ provides evidence contradicting node $v$.
    \item \textbf{Derives.} Node $v$ follows logically from node $u$.
\end{itemize}

We instruct the builder LLM to draw edges only along the temporal order of $\tau$ (i.e., $u$ precedes $v$), so that $\mathcal{G}$ is acyclic. In practice, at least 98.2\% of the DAGs are acyclic (Appendix~\ref{app:dag_fidelity}).

\subsection{Confidence calibration via DAG}
\label{sec:method:calibration}

While existing approaches aggregate risk along a single linear trajectory, DoG estimates confidence in two steps based on the extracted graph $\mathcal{G}$.
We first map $\mathcal{G}$ to an 8-dimensional feature vector $x \in \mathbb{R}^{8}$ that combines graph-level and node-level signals, and then pass $x$ through a logistic regression to obtain the confidence score $c \in [0, 1]$.

\paragraph{Feature extraction.}
The feature vector $x$ consists of two complementary parts.

First, \textbf{node-level signals} measure local properties of individual nodes, such as logical leaps between reasoning steps, hedging in the agent's reasoning, and the satisfaction of \textit{Constraint} nodes.

Second, \textbf{graph-level signals} measure structural properties of $\mathcal{G}$ that a linear trajectory cannot expose.
A challenge in extracting them is that exploratory dead-ends and steps that support the final answer coexist in $\mathcal{G}$.
To separate the two, we define the \textit{Answer Chain} as the ancestor set of the final answer node $v_a$:
\begin{equation}
\label{eq:answer_chain}
    \mathcal{A}(v_{a}) = \{ v \in \mathcal{V} \mid v \rightsquigarrow v_{a} \text{ in } \mathcal{G} \},
\end{equation}
where $v \rightsquigarrow v_{a}$ denotes a directed path along parent links of any edge type, and $v_a \in \mathcal{A}(v_a)$.
Concrete graph-level features include the observation bottleneck of $\mathcal{A}(v_{a})$ and the number of orphan nodes outside it---neither of which admits a linear-trajectory analog.

The precise definitions of all eight features are given in Appendix~\ref{app:features}, and see Table~\ref{tab:loo-features} for the effect of each feature on the calibration performance [Section~\ref{sec:experiments:ablation}].

\paragraph{Calibration model.}
The raw feature vector $x$ is first standardized using statistics $(\hat{\mu}, \hat{\sigma})$ computed on the training folds only, yielding $z = (x - \hat{\mu}) / \hat{\sigma}$.
The confidence score is then calculated via a simple logistic regression:
\begin{equation}
    c \;=\; \sigma(b + w^{\top} z) \;=\; \frac{1}{1 + \exp\!\left(-(b + w^{\top} z)\right)},
\end{equation}
where the learned weights $w \in \mathbb{R}^{8}$ dynamically adjust confidence based on the DAG's structural health, and the intercept $b \in \mathbb{R}$ absorbs the base-rate accuracy of the calibration pool.
The calibrator has only $|\theta| = 9$ learnable scalars in total, by design.

\paragraph{Fitting protocol.}
We fit a dedicated calibrator per evaluation cell---a (dataset, base LLM, tool regime) triple---and report out-of-fold predictions. The results in the main paper use per-cell settings for the number of folds, seed repeats, and $C$, several of them chosen on the cell's own out-of-fold metrics. The appendix analyses of non-DAG features, transfer, and DAG builders use nested cross-validation, which keeps the choice of $C$ out of the reported predictions (Appendix~\ref{app:weight}).

\section{Experiments}
\label{sec:experiments}
 
\begin{table*}
    \centering
    \caption{Main calibration results across benchmarks. \textbf{Bold} and \underline{underline} denote the best and second-best values in each column. Base accuracies: 35.5\% (GPQA), 64.2\% (GAIA), 22.0\% (HLE). DoG values are means over 5 runs (standard deviations and per-run data are in Appendix~\ref{app:results}). $^{\dagger}$HTC results are copied from the original paper, where base LLM and base accuracy differ from our setup.}
    \label{tab:main}
    \footnotesize
    \begin{tabular}{l ccc ccc ccc}
    \toprule
    \textbf{Method} & \multicolumn{3}{c}{\textbf{GPQA}} & \multicolumn{3}{c}{\textbf{GAIA}} & \multicolumn{3}{c}{\textbf{HLE}} \\
    \cmidrule(lr){2-4} \cmidrule(lr){5-7} \cmidrule(lr){8-10} 
     & ECE $\downarrow$ & Brier $\downarrow$ & AUROC $\uparrow$ & ECE $\downarrow$ & Brier $\downarrow$ & AUROC $\uparrow$ & ECE $\downarrow$ & Brier $\downarrow$ & AUROC $\uparrow$ \\
    \midrule
    \multicolumn{10}{l}{\textcolor{gray}{\textit{Zero-shot}}} \\
    P(True) & 0.406 & 0.394 & 0.666 & 0.173 & \underline{0.223} & \underline{0.715} & 0.453 & 0.434 & 0.547 \\
    Verbalized & 0.282 & 0.287 & \underline{0.729} & 0.150 & 0.235 & 0.655 & 0.332 & 0.290 & 0.637 \\
    Hedging & 0.205 & 0.254 & 0.728 & 0.297 & 0.318 & 0.661 & 0.182 & 0.223 & 0.626 \\
    \midrule
    \multicolumn{10}{l}{\textcolor{gray}{\textit{Supervised}}} \\
    TRACER & \underline{0.058} & 0.221 & 0.616 & \underline{0.054} & 0.230 & 0.547 & 0.088 & 0.167 & 0.632 \\
    HTC$^{\dagger}$ & 0.102 & \underline{0.213} & 0.706 & 0.142 & 0.233 & 0.686 & \textbf{0.031} & \textbf{0.090} & \underline{0.644} \\
    \textbf{DoG (ours)} & \textbf{0.045} & \textbf{0.195} & \textbf{0.731} & \textbf{0.041} & \textbf{0.194} & \textbf{0.727} & \underline{0.056} & \underline{0.156} & \textbf{0.709} \\
    \bottomrule
    \end{tabular}
\end{table*}

\subsection{Experimental setup}

\paragraph{Tasks and benchmark datasets.}
To evaluate DoG, we consider three public benchmarks that expose various failure modes.
Each benchmark offers a distinct axis of reasoning and vulnerability:
\textbf{GAIA}~\citep{mialon2024gaia} evaluates long-horizon, tool-mediated problem solving, where failures often arise from how agents retrieve, combine, and rely on external evidence. 
\textbf{GPQA}~\citep{rein2024gpqa} evaluates difficult scientific reasoning, where failures are more likely to stem from domain reasoning errors than from tool use failures.
\textbf{HLE-Verified}~\citep{zhai2026hle} evaluates frontier-level question answering across diverse domains, where agents may produce plausible answers despite weak or incomplete support. 
Together, these benchmarks allow us to evaluate DoG across tool-intensive execution, domain-specialized reasoning, and broad knowledge uncertainty while keeping the agent harness and post-hoc calibration protocol fixed. 
Dataset splits, sample counts, and answer-format details are provided in Appendix~\ref{app:benchmark_details}.

\paragraph{Agent setup.} 
We use a unified tool-augmented agent harness across all benchmarks.
For each instance, the agent alternates between reasoning and tool use before returning a final answer.
The base LLM, decoding parameters, prompt template, tool interface, and stopping criterion are held fixed across calibration methods. 
Full details regarding these configurations, exact prompts, and hyperparameters are provided in Appendix~\ref{app:agent_config}.
This setup ensures that calibration differences reflect the confidence estimator rather than changes in agent behavior.

\paragraph{Evaluation protocol and metrics.}
For each benchmark dataset, we first run the agent once to obtain a completed trajectory $\tau$ and final prediction $y$.
All confidence estimators are then evaluated post-hoc on this fixed trajectory, hence the differences in calibration performance reflect the estimator, rather than variation in sampling or tool execution.
At test time, confidence estimators may inspect the trajectory and final prediction, but may not modify the trajectory, re-run the agent, or access ground-truth responses.
Given $\tau$ and $y$, each method outputs a scalar confidence score $\hat{p} \in [0,1]$ estimating the probability that $y$ is correct, which is evaluated against the binary correctness label derived from the answer.

To evaluate the quality of these confidence estimates, we use Expected Calibration Error (ECE)~\citep{guo2017calibration}, Brier score~\citep{VERIFICATIONOFFORECASTSEXPRESSEDINTERMSOFPROBABILITY}, and AUROC~\citep{fawcett2006introduction}.
ECE and Brier score are the primary calibration metrics: ECE measures the gap between predicted confidence and empirical accuracy across confidence bins, while Brier score measures the squared error of the probabilistic prediction. We compute ECE with the standard equal-width estimator using $M=10$ bins. Results under other estimators are in Appendix~\ref{app:ece_estimators}.
We also consider AUROC as a discrimination metric, capturing whether confidence scores rank correct answers above incorrect ones rather than whether the scores are calibrated probabilities.

\paragraph{Baselines.}
We compare DoG against representative confidence estimation baselines. 
To ensure a fair comparison, all baselines are evaluated post-hoc and given the identical fixed trajectory $\tau$ as context, and we restrict our comparison to single-pass (sampling-free) methods that do not require additional agent rollouts; detailed prompts and hyperparameters are provided in Appendix~\ref{app:baseline}. 
We organize the baselines along the same two axes used to characterize the limitations of prior work in Section~\ref{sec:intro}: whether they treat $\tau$ as a flat (linear) context or operate on its execution steps, and whether they require token-level log-probabilities or external models.

\textit{Static LLM baselines.} Following the taxonomy of~\citet{tao2025revisitinguncertaintyestimationcalibration}, we select one representative from each of the three families: P(True)~\citep{kadavath2022languagemodelsmostlyknow} for token probability-based uncertainty (TPU), Verbalized Confidence~\citep{tian2023just} for numerical verbal uncertainty (NVU), and Linguistic Hedging~\citep{tao2025revisitinguncertaintyestimationcalibration} for linguistic verbal uncertainty (LVU).
All three are adapted to the agentic setting by prepending the entire trajectory $\tau$ as a single flat textual context.
\begin{itemize}
    \item \textbf{P(True)} prompts the model to judge whether the proposed answer $y$ is correct given $\tau$, and takes the probability assigned to the ``True'' token as the confidence score.
    \item \textbf{Verbalized Confidence} asks the agent to report a numerical confidence for $y$ given $\tau$.
    \item \textbf{Linguistic Hedging} prompts the agent to reflect on $y$ given $\tau$ in natural language and uses an LLM judge to map implicit linguistic cues (e.g., hedging words such as ``probably'') to a numerical uncertainty score, rather than relying on explicitly reported probabilities.
\end{itemize}

\textit{Agent-specific baselines.}
We further compare against recent state-of-the-art methods explicitly designed to use the execution steps of agentic trajectories.
Although these methods exploit the step-wise structure of $\tau$, they still treat it as a one-dimensional, time-ordered sequence, and rely on token-level log-probabilities or auxiliary external scoring models to obtain uncertainty signals.
They also require labeled trajectories from a held-out validation set to fit their internal parameters.
\begin{itemize}
    \item \textbf{TRACER}~\citep{tayebati2026tracertrajectoryriskaggregation} aggregates step-wise signals into a trajectory-level risk score via a tail-focused risk functional with a max-composite step risk, where the semantic repetition and coherence signals are computed using an external sentence-embedding model.
    \item \textbf{HTC}~\citep{zhang2026agenticconfidencecalibration} extracts hand-crafted process-level features from the agent's token-level log-probability trajectory, and fits a regularized linear logistic calibrator on these features. Since its official implementation is not publicly available, we report the numbers from the original paper as a reference.
\end{itemize}

\subsection{Main results: Calibration performance}
\label{sec:experiments:results}
 
Table~\ref{tab:main} reports calibration performance on three benchmarks.
DoG ranks first or second in all nine (benchmark, metric) cells, a level of consistency not achieved by any competing method.
It obtains the best results on all three metrics for GPQA and GAIA, and trails only HTC on HLE ECE and Brier.
DoG results are averaged over five independent DAG generations on the same trajectories; per-cell standard deviations (max $\sigma_{\mathrm{ECE}} = 0.017$, $\sigma_{\mathrm{Brier}} = 0.009$, $\sigma_{\mathrm{AUROC}} = 0.028$ [Appendix~\ref{app:results}]) preserve the ranking at $\pm 1\sigma$ in every cell except GPQA AUROC, where DoG leads Verbalized by $0.002$, within run-to-run variation.
The agent-specific methods (DoG, TRACER, HTC) are all supervised: DoG's calibrator is fit out-of-fold [Appendix~\ref{app:weight}], TRACER is tuned via grid search, and HTC is fit as a supervised logistic calibrator on its log-probability features (see Appendix~\ref{app:baseline} for full description for the baselines). 
The static LLM baselines (P(True), Verbalized, Hedging) are zero-shot.
DoG nonetheless leads TRACER on every cell and HTC on seven of nine, suggesting that its gains are not simply obtained from supervised tuning.

\begin{figure}
    \centering
    \includegraphics[width=\linewidth]{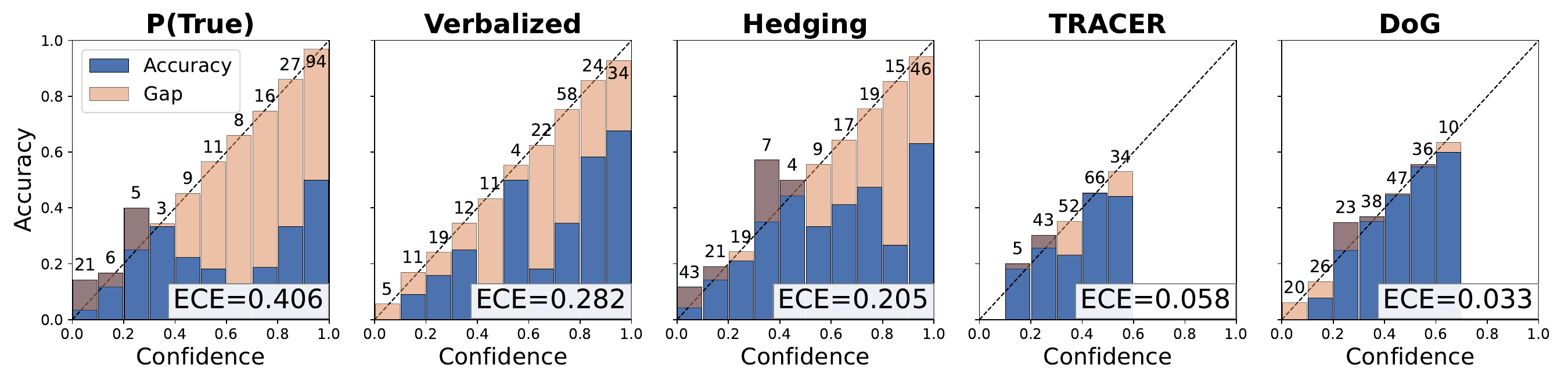}
    \caption{
    Reliability diagrams on GPQA (HLE and GAIA in Appendix~\ref{app:results}). DoG is shown for Run 2 in Table~\ref{tab:dag-variance-full}, since per-bin accuracies cannot be averaged across runs.
    }
    \label{fig:reliability_diagrams}
    \vskip -0.15in
\end{figure}
 
The static LLM baselines collapse as benchmark difficulty rises: P(True)'s ECE grows monotonically from $0.173$ on GAIA to $0.453$ on HLE, the confirmation-bias failure anticipated when a verifier judges from a flattened trajectory.
The agent-specific baselines, TRACER and HTC, partially close this gap but still treat the trajectory as a one-dimensional sequence.
TRACER pays the cost most visibly: the weakest GAIA AUROC of any method ($0.547$), unable to separate correct from incorrect rollouts despite competitive ECE.
Figure~\ref{fig:reliability_diagrams} makes the failure mode concrete: TRACER's predictions never extend beyond mid confidence ($\sim 0.6$), suppressing risk by avoiding confident claims rather than discriminating among them.
DoG instead maps the topological dependencies among steps, preserving signals (such as the observation bottleneck on the Answer Chain or the orphan-node count) that have no direct analog in a linear trajectory.
Section~\ref{sec:experiments:ablation} reports a leave-one-out ablation in which every feature contributes positively to ECE; removing the chain-restricted weakest-link feature alone degrades AUROC by $0.060$, three to four times larger than any other feature, indicating that DAG-derived signals are decisive for discrimination.
 
The two cells in which DoG does not lead are both HLE losses to HTC and should be carefully interpreted, since they are obtained under different base-agent accuracy regimes.
HTC's results come from using GPT-4.1 at $5.4\%$ HLE accuracy \citep{hle_leaderboard_2025}, while ours uses GPT-5.4-nano at $22\%$.
Because the baseline Brier score for a naive constant predictor is $p(1-p)$, the two settings naturally induce different scales, making raw Brier scores difficult to compare directly ($0.051$ vs. $0.172$).
This regime can also make ECE less informative, since a constant predictor at $p = 0.054$ already attains $\mathrm{ECE} = 0$.
Normalizing via the Brier Skill Score, $\mathrm{BSS} = 1 - \mathrm{Brier} / p(1-p)$, yields 
(i) $\mathrm{BSS} = -0.76$ for HTC, indicating worse performance than the trivial base-rate predictor under this normalization, and 
(ii) $\mathrm{BSS} = +0.091$ for DoG, the highest among the compared HLE results (TRACER: $+0.027$; all static LLM baselines are negative).
Compatibility analyses for various kinds of base LLMs and tool sets are shown in Section~\ref{sec:experiments:compatibility}.
DoG adds one post-hoc LLM call per task, at a bounded cost of about \$0.0023 regardless of trajectory length. This overhead is small, under 10\% of the agent's rollout cost on GAIA. Verbalized Confidence can be cheaper on short trajectories (GPQA, HLE), but its cost grows with trajectory length, so DoG is already cheaper on long GAIA trajectories [Appendix~\ref{app:cost_analysis}].

\subsection{Analysis: Feature importance}
\label{sec:experiments:ablation}

\begin{figure}
    \centering
    \begin{minipage}{0.62\textwidth}
        \centering
        \footnotesize
        \captionof{table}{Leave-one-out feature ablation on GAIA. $\Delta$ denotes the change relative to the full-feature baseline.}
        \label{tab:loo-features}
        \begin{tabular}{lccc}
            \toprule
            Dropped feature & $\Delta$ECE $\uparrow$ & $\Delta$Brier $\uparrow$ & $\Delta$AUROC $\downarrow$ \\
            \midrule
            Low-Plausibility Inferences & +0.0662 & +0.0034 & -0.0174 \\
            Constraint Satisfaction & +0.0312 & +0.0020 & -0.0136 \\
            Hedged Claims & +0.0298 & +0.0027 & -0.0157 \\
            High-Plausibility Inferences & +0.0219 & -0.0009 & +0.0080 \\
            Orphan Ratio & +0.0175 & -0.0003 & +0.0014 \\
            Orphan Count & +0.0135 & -0.0010 & +0.0021 \\
            Answer Consistency & +0.0112 & -0.0009 & -0.0018 \\
            Chain-Restricted Weakest Link & +0.0060 & +0.0018 & -0.0596 \\
            \bottomrule
        \end{tabular}
    \end{minipage}
    \hfill
    \begin{minipage}{0.36\textwidth}
        \centering
        \includegraphics[width=\textwidth]{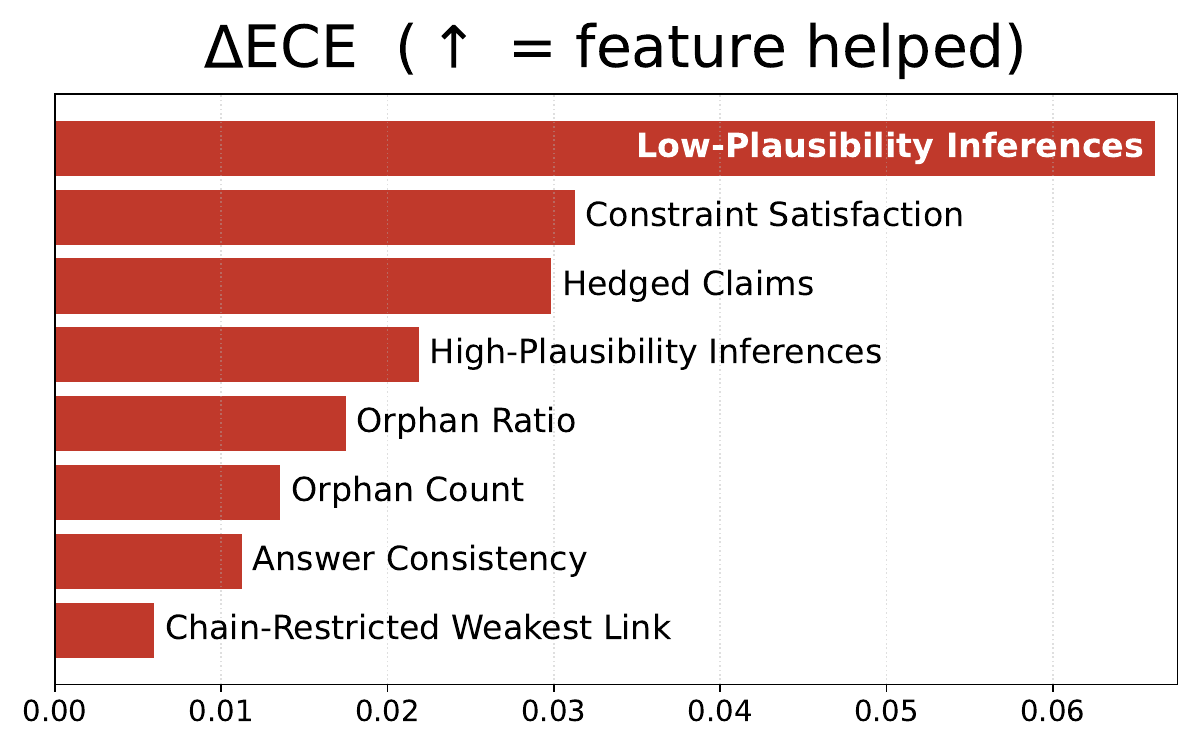}
        \caption{$\Delta$ECE per dropped feature on GAIA. Results for $\Delta$Brier and $\Delta$AUROC are in Table~\ref{tab:loo-features}.}
        \label{fig:features}
    \end{minipage}
\end{figure}

To evaluate the contribution of each feature in DoG, we conduct a leave-one-out (LOO) ablation under the calibration protocol in Appendix~\ref{app:weight}.
We compare each change $\Delta$ with GAIA's run-to-run standard deviations ($\sigma_{\mathrm{ECE}} = 0.008$, $\sigma_{\mathrm{Brier}} = 0.009$, and $\sigma_{\mathrm{AUROC}} = 0.027$; [Appendix~\ref{app:results}]) to assess whether the effect is larger than the variation.
On ECE, seven of eight features have $\Delta$ above one $\sigma_{\mathrm{ECE}}$, with Low-Plausibility Inferences the largest single-feature contributor at $+0.0662$ (about $8\sigma$).
Constraint Satisfaction ($+0.0312$) and Hedged Claims ($+0.0298$) follow at $\sim 4\sigma$ each, and Figure~\ref{fig:features} visualizes the full ECE ranking.
The structurally correlated pair Orphan Ratio and Orphan Count ($\rho = 0.90$) retain distinct $\sim 2\sigma$ effects under L2 regularization, justifying their joint inclusion.
By contrast, no $\Delta$Brier exceeds $\sigma_{\mathrm{Brier}}$ (largest $+0.0034$, $\sim 0.4\sigma$).
Hence, it does not support strong per-feature Brier claims on GAIA.
The Brier improvement reported in Table~\ref{tab:main} remains robust as a property of the full DoG feature suite.

On AUROC, only Chain-Restricted Weakest Link exceeds $\sigma_{\mathrm{AUROC}}$: dropping this feature degrades AUROC by $0.0596$ ($\sim 2.2\sigma$), three to four times larger than the effect of any other feature.
This feature is also weakly correlated with the rest of the feature suite ($|\rho| \leq 0.09$) and suggesting that it captures a discrimination signal that is not well represented by the other seven features.
Thus, this analysis identifies the answer-chain-level weakest-link signal as the main contributor to DoG's ranking accuracy on GAIA, consistent with the mechanism claimed in Section~\ref{sec:experiments:results}.

Appendix~\ref{app:non_dag} also compares DoG with feature sets that need no graph, namely trajectory statistics, the same semantic judgments elicited as a flat list, and DoG without topology. DoG has the best Brier score and AUROC on every benchmark but not the lowest ECE, so node-level semantic judgments carry much of the calibration signal while the graph structure mainly adds discrimination.

\subsection{Application: Test-time scaling with DoG}
\label{sec:experiments:application}
Beyond calibration metrics, we evaluate whether DoG provides a useful confidence signal for downstream decisions.
We run the GPT-5.4-nano agent four more times on each of the 165 GAIA tasks, score every new rollout with a calibrator fit on the original GAIA trajectories, and select one answer per task. No labels from the new rollouts are used.
Picking the rollout with the highest DoG score (DoG argmax) improves on a single rollout by $2.6$ points but trails majority voting ($0.491$ vs.\ $0.504$ in Table~\ref{tab:test_time_scaling}). Agreement is the stronger signal here. DoG separates correct from incorrect rollouts well when they are pooled across tasks (AUROC $0.74$), but less well among the four rollouts of one task, which share the task's difficulty (within-task AUROC $0.60$).

\begin{wraptable}{r}{8.2cm}
\vspace{-0.3em}
\footnotesize
\centering
\caption{Best-of-4 trajectory selection accuracy on all 165 GAIA tasks.}
\label{tab:test_time_scaling}
\begin{tabular}{lcc}
\toprule
\textbf{Selection Method} & \textbf{Accuracy} & \textbf{$\Delta$ vs.\ Mean} \\
\midrule
Mean Single Rollout              & 0.465 & --- \\
Majority Vote \citep{wang2023selfconsistency} & 0.504 & +0.038 \\
\midrule
DoG Argmax                       & 0.491 & +0.026 \\
\textbf{DoG-Weighted Vote}       & \textbf{0.533} & \textbf{+0.068} \\
\midrule
Oracle (Any Correct)             & 0.630 & +0.165 \\
\bottomrule
\end{tabular}
\vspace{-0.8em}
\end{wraptable}
Combining the two works best. Weighting each vote by its DoG score raises accuracy to $0.533$ ($+3.0$ points over majority voting) and recovers $41\%$ of the gap between the mean single rollout and the oracle, compared with $23\%$ for majority voting alone.
In our runs, the weights never overturn a strict plurality, so DoG changes the outcome only on the 39 tasks where the plurality is tied.
On these tasks, DoG-weighted voting picks a correct answer in $31\%$ of cases, versus $18\%$ expected under random tie-breaking.
Because DoG needs only one auxiliary LLM call per rollout for DAG construction, it provides a lightweight selection signal without extra agent rollouts or external reward models.
Appendix~\ref{app:bestofn} gives the setup details and a breakdown by vote pattern.

\subsection{Compatibility: DoG across agent environments}
\label{sec:experiments:compatibility}

A confidence estimator that is useful in practice must remain effective when the underlying agent stack changes, either by swapping the language model driving the agent or by reconfiguring the inventory of tools available to it. We therefore stress-test DoG on the GAIA benchmark along these two axes and summarize the results in Tables~\ref{tab:model_compatibility} and~\ref{tab:tool_compatibility}.
 
\begin{wraptable}[11]{r}{7cm}
    \vspace{-1.3em}
    \footnotesize
    \centering
    \caption{Compatibility across base models.}
    \label{tab:model_compatibility}
    \begin{tabular}{lccc}
    \toprule
        \textbf{Model} & \textbf{ECE} $\downarrow$ & \textbf{Brier} $\downarrow$ & \textbf{AUROC} $\uparrow$ \\
        \midrule
        GPT-5.4               & 0.057 & 0.197 & 0.694 \\
        GPT-5.4-nano          & 0.041 & 0.194 & 0.727 \\
        Claude-opus-4.7       & 0.056 & 0.158 & 0.719 \\
        Claude-haiku-4.5      & 0.069 & 0.198 & 0.677 \\
        Gemini-3.1-pro        & 0.042 & 0.157 & 0.675 \\
        Gemini-3.1-flash-lite & 0.087 & 0.216 & 0.698 \\
        Qwen-3.5-35B-A3B      & 0.061 & 0.196 & 0.698 \\
        \bottomrule
    \end{tabular}
\end{wraptable}
 
\paragraph{Compatibility across base models.}
Table~\ref{tab:model_compatibility} evaluates DoG when the underlying agent is instantiated with seven different LLMs spanning a wide range of vendors, capacity tiers, and architectures: frontier closed-weight models (GPT-5.4, Claude-opus-4.7, Gemini-3.1-pro), their efficient counterparts (GPT-5.4-nano, Claude-haiku-4.5, Gemini-3.1-flash-lite), and an open-weight mixture-of-experts model (Qwen-3.5-35B-A3B). Across all seven backbones, DoG produces well-calibrated and discriminative estimates: ECE remains below $0.09$, AUROC stays above $0.67$, and no model exhibits a degenerate failure mode along any of the three metrics.
The narrow range across vendors and capacity tiers suggests that DoG does not strongly depend on a particular model family's output style.
This stability is consistent with the use of structural signals from DoG, such as grounding edges, branching structure, and tool-call dependencies, rather than surface-level token patterns.

\begin{wraptable}[9]{r}{6cm}
    \vspace{-1.3em}
    \footnotesize
    \centering
    \caption{Compatibility across tool sets (base model: GPT-5.4-nano).}
    \label{tab:tool_compatibility}
    \begin{tabular}{lccc}
      \toprule
      \textbf{Tool Set}   & \textbf{ECE} $\downarrow$ & \textbf{Brier} $\downarrow$ & \textbf{AUROC} $\uparrow$ \\
      \midrule
      No Tool    & 0.027 & 0.032 & 0.908 \\
      Basic Tool & 0.041 & 0.143 & 0.825 \\
      Full Tool  & 0.041 & 0.194 & 0.727 \\
      \bottomrule
    \end{tabular}
\end{wraptable}
 
\paragraph{Compatibility across tool sets.} Table~\ref{tab:tool_compatibility} fixes the backbone and instead varies the action space available to the agent across three regimes: \textit{No Tool} (pure chain-of-thought reasoning), \textit{Basic Tool} (only web available), and \textit{Full Tool} (the complete suite used in our main experiments). Calibration error (ECE) remains low across all three regimes ($\leq 0.041$). Part of this reflects the low base accuracy without tools (6.4\%), where a constant prediction at the base rate would already have near-zero ECE and a Brier score of 0.060, so AUROC is the more informative comparison there. AUROC and Brier do shift across regimes, with discrimination becoming harder as more tools are introduced. We emphasize that this shift is not a degradation of DoG itself but a reflection of intrinsic task difficulty: a richer toolset unlocks longer-horizon, multi-step problems that are inherently harder to predict correctly, with deeper DAGs, more branching, and more tool-induced failure modes. Even under this most demanding regime, DoG surpasses the strongest baselines reported in our main experiments [Section~\ref{sec:experiments:results}] under the same Full Tool conditions.

\paragraph{Three levels of robustness.}
We separate three levels at which robustness can hold. (i)~\emph{Per-setting calibration.} With a calibrator fit in each setting, DoG stays calibrated and discriminative across all seven backbones and three tool regimes (Tables~\ref{tab:model_compatibility} and~\ref{tab:tool_compatibility}). (ii)~\emph{Zero-shot ranking.} A calibrator fit on one benchmark, backbone, or tool regime and applied unchanged to the others keeps its ranking. Mean AUROC changes by only $-0.007$, $-0.017$, and $-0.008$ across benchmarks, backbones, and tool regimes, whereas the transfer results reported in HTC's original paper, under a different base LLM, show its mean AUROC falling from $0.679$ to $0.567$ (Appendix~\ref{app:transfer}). (iii)~\emph{Zero-shot calibration.} Absolute calibration does not transfer. Zero-shot ECE rises to $0.198$, $0.121$, and $0.247$, following the gap in base accuracy between source and target. Re-estimating only the intercept $b$ on labeled target data closes $93\%$, $79\%$, and $79\%$ of this gap, but that is target adaptation rather than zero-shot calibration. We therefore claim robustness at levels (i) and (ii) and treat (iii) as a limitation (Section~\ref{sec:conclusion}).

%%%%%%%%%%%
\section{Conclusion}
\label{sec:conclusion}

We presented \textbf{DAG of Grounds (DoG)}, a post-hoc calibration framework that restructures a black-box agent's trajectory into a DAG and maps it to a calibrated scalar over node- and graph-level features. Across GPQA, GAIA, and HLE-Verified, DoG ranks first or second on every (benchmark, metric) cell, remains calibrated across seven base LLMs and three tool regimes when fit in each setting, and keeps its ranking without refitting across benchmarks, backbones, and tool regimes---all without logits, external models, or additional rollouts. Used to weight votes over four rollouts, it also recovers $41\%$ of the oracle gap in Best-of-$4$ selection. DoG has three main limitations. First, its DAGs are built by an LLM, by default the agent's own model, and contain errors. Human validation finds 8.0\% of randomly sampled edges unsupported, based on a single annotator, although other LLMs used as builders show no systematic self-construction bias (Appendix~\ref{app:dag_fidelity}). Second, the calibrator is fit on labeled trajectories from the target setting. Its ranking transfers without refitting, but its absolute calibration does not, and refitting the intercept recovers it only with target labels (Appendix~\ref{app:transfer}). Third, DoG adds one post-hoc LLM call per trajectory (Appendix~\ref{app:cost_analysis}), which stays off the agent's critical path but delays the confidence score by one call. Our lightweight calibrator may also compress higher-order topological signals. Future work includes label-free calibration under distribution shift, richer GNN-based readouts over the DAG, and integration into online agent control loops for early stopping and tool-budget allocation. We release an interactive diagnostic tool [Appendix~\ref{app:playground}] to facilitate these directions and hope that explicitly modeling the graph structure of agent reasoning becomes a standard component of future calibration research.

\begin{ack}
This work was supported by Institute for Information \& communications Technology Planning \& Evaluation (IITP) grant funded by the Korea government (MSIT) (RS-2019-II190075, Artificial Intelligence Graduate School Program (KAIST)).
We also sincerely thank Daehee Han, HyunKyu Kim, Yeeun Yoo, and Youngjun Kwak of the KakaoBank Financial Tech Lab for their helpful discussions.
The authors declare no competing interests.
\end{ack}

\clearpage
\bibliographystyle{plainnat}
\bibliography{references}

%%%%%%%%%%%%%%%%%%%%%%%%
\clearpage
\appendix

\section{Release: an interactive diagnostic tool}
\label{app:playground}

We provide a web-based interactive diagnostic tool for constructing reasoning DAGs
from LLM trajectories and measuring confidence calibration. The diagnostic tool is
publicly accessible at:

\begin{center}
\url{https://calibration-playground.vercel.app/}
\end{center}

This platform offers a range of functionalities to facilitate experimentation with DAG-based confidence estimation.
The core features include, but are not limited to, the following:
\begin{enumerate}
    \item \textbf{Task authoring and dataset import.} Creating tasks
    consisting of a question and ground-truth answer, either manually or by
    importing benchmark splits (e.g., GPQA) from the Hugging Face Hub.
    \item \textbf{Trajectory generation.} Producing a reasoning trajectory
    and final answer for each task using a configurable LLM under the
    three tool regimes of Appendix~\ref{app:agent_config}: no tools, basic
    tools (web search and webpage visits), or all tools (adding Python
    execution, image inspection, and audio transcription).
    \item \textbf{DAG construction.} Decomposing a trajectory
    into a DAG of atomic claims, where each node carries
    a textual claim, parent dependencies, and more.
    \item \textbf{Confidence estimation.} Extracting the eight node- and
    graph-level features from the DAG and mapping them to a calibrated
    confidence with the logistic regression calibrator
    (Section~\ref{sec:method:calibration}), alongside a baseline verbal
    self-confidence elicited directly from the model.
    \item \textbf{Automated scoring.} Grading the final answer against the
    ground truth with benchmark-specific rules, namely normalized exact
    match for numeric, list, and string answers following the official GAIA
    scorer and option-letter matching for multiple-choice questions, or with
    an optional LLM judge that uses the official HLE grading prompt for
    open-ended answers.
    \item \textbf{Calibration analytics.} Visualizing the relationship
    between predicted confidence (DAG-derived and verbal) and empirical
    accuracy across tasks through calibration plots.
    \item \textbf{Configuration and customization.} Selecting the model
    provider, API endpoint, model, and tool regime, and overriding the
    prompts of the trajectory and DAG construction stages.
    \item \textbf{Data portability.} Persisting all tasks, trajectories,
    DAGs, and scores locally in the browser, with import and export
    support in JSON format.
\end{enumerate}

\section{Algorithm for DAG of Grounds (DoG)}
\label{app:pseudocode}

Algorithm~\ref{alg:dog_framework} provides a comprehensive, step-by-step pseudo-code for the DoG framework.
As a post-hoc calibrator, DoG operates on a completed trajectory to estimate its reliability.
The algorithm explicitly consists of the three core phases: restructuring the 1D trace into an epistemic DAG while isolating the genuine Answer Chain, extracting topological and semantic features, and computing the final calibrated confidence by applying the fitted logistic regression model.

\begin{algorithm}[ht]
    \caption{\textbf{Overall framework of DAG of Grounds (DoG)}}
    \label{alg:dog_framework}
    \begin{algorithmic}[1]
    \Require Query $x$, completed agent trajectory $\tau$, and final answer $y$
    \Require An auxiliary Calibrator LLM $\mathcal{M}_{cal}$
    \Require Standardization pool statistics $(\hat{\mu}, \hat{\sigma})$, Learned LR weights $w \in \mathbb{R}^8$ and intercept $b \in \mathbb{R}$
    \Ensure Calibrated confidence score $c \in [0,1]$
    
    \Statex \textbf{\textit{// Stage 1: DAG Construction \& Structural Isolation [Section~\ref{sec:method:construction}]}}
    \State $\mathcal{G}(\mathcal{V}, \mathcal{E}) \gets \textsc{ParseZeroShotDAG}(\mathcal{M}_{cal}, x, \tau, y)$ 
    \Comment{Distill into taxonomy}
    \State $v_a \gets \text{Unique Answer node in } \mathcal{V}_A$ 
    \State $\mathcal{A}(v_a) \gets \{ v \in \mathcal{V} \mid v \rightsquigarrow v_a \text{ in } \mathcal{G} \}$ \Comment{Isolate genuine load-bearing Answer Chain}
    \State $\mathcal{V}_{orphan} \gets \mathcal{V} \setminus \mathcal{A}(v_a)$ \Comment{Isolate exploratory dead-ends}
    
    \Statex \textbf{\textit{// Stage 2-1: Topological Feature Extraction [Section~\ref{sec:method:calibration}]}}
    \State $\mathbf{x}_{graph} \gets \textsc{ExtractGraphSignals}(\mathcal{G}, \mathcal{A}(v_a), \mathcal{V}_{orphan})$ 
    \Comment{e.g., chain-restricted bottleneck}
    \State $\mathbf{x}_{node} \gets \textsc{ExtractNodeSignals}(\mathcal{G})$ \Comment{e.g., logical leaps, hedges, constraints}
    \State $\mathbf{x} \gets \text{Concat}(\mathbf{x}_{graph}, \mathbf{x}_{node}) \in \mathbb{R}^8$ \Comment{Form the fixed-dimensional feature vector}
    
    \Statex \textbf{\textit{// Stage 2-2: Parametric Calibration Model [Section~\ref{sec:method:calibration}]}}
    \State $\mathbf{z} \gets (\mathbf{x} - \hat{\mu}) / \hat{\sigma}$ \Comment{Standardize with training-fold statistics}
    \State $c \gets \frac{1}{1 + \exp(-(b + w^\top \mathbf{z}))}$ \Comment{Compute probability via logistic regression}
    
    \State \Return $c$
    \end{algorithmic}
\end{algorithm}

%%%%%
\clearpage
% \section{Benchmarks and baselines}
% \label{app:extended_setup}

% This section provides comprehensive details regarding the benchmark datasets [Appendix~\ref{app:benchmark_details}] and the implementation of baseline methods [Appendix~\ref{app:baseline}] used to evaluate the DoG framework.

\section{Benchmark datasets}
\label{app:benchmark_details}
To comprehensively evaluate the calibration performance of the DoG framework, we utilize three highly challenging, frontier-level benchmarks. To ensure a reproducible and balanced evaluation, we sample subsets from the official validation or test splits using a seeded Fisher-Yates shuffle (seed = 42). Below, we detail the characteristics, sample sizes, and scoring protocols for each dataset.

\paragraph{GAIA.}
GAIA~\citep{mialon2024gaia} is designed to evaluate general-purpose AI assistants on long-horizon tasks that require multi-step reasoning, tool orchestration, and web browsing. 
\begin{itemize}[leftmargin=*, topsep=2pt, itemsep=2pt]
    \item \textbf{Setup \& sampling:} We use all $N=165$ questions in the \texttt{2023\_all} validation split, which encompasses a comprehensive mixture of all difficulty tiers (Levels 1, 2, and 3).
    \item \textbf{Scoring protocol:} The dataset naturally expects concise, definitive answers (e.g., specific numbers, entities, or short strings). We utilized a strict, normalized exact-match (EM) scoring function as defined in the official GAIA evaluation scripts to determine task success.
\end{itemize}

\paragraph{GPQA.}\label{app:gpqa}
GPQA~\citep{rein2024gpqa} is a challenging dataset comprising PhD-level scientific questions spanning physics, biology, and chemistry. It specifically tests deep domain expertise.
\begin{itemize}[leftmargin=*, topsep=2pt, itemsep=2pt]
    \item \textbf{Setup \& sampling:} We evaluate agents on the \texttt{gpqa\_main} split. To significantly increase the reasoning difficulty and enforce rigorous generative reasoning, we evaluate GPQA in an \textit{open-ended} configuration by entirely dropping the four multiple-choice options.
    \item \textbf{Offline filtering:} Removing the options leaves some question stems ill-posed (e.g., stems that say ``Which of the following...''). For each of the 448 questions in \texttt{gpqa\_main}, we ask \texttt{GPT-5.4-nano} whether the stem needs the hidden choices to be answered, and take a 3-call majority vote. This flags 126 stems (28\%) and leaves 322 open-ended questions, from which we sample $N=200$ tasks with seed 42.
    \item \textbf{Scoring protocol:} Since the output format is open-ended, we employed an LLM-as-a-judge (\texttt{GPT-5.4-nano}) to evaluate whether the agent's derived answer semantically matched the ground-truth string.
\end{itemize}

\paragraph{HLE-Verified.}
HLE-Verified~\citep{zhai2026hle,hle2025} represents the extreme frontier of reasoning benchmarks, designed to be highly resistant to current scaling paradigms. It involves complex, multi-disciplinary question answering where even state-of-the-art models frequently fail despite producing highly confident, plausible-sounding rationales.
\begin{itemize}[leftmargin=*, topsep=2pt, itemsep=2pt]
    \item \textbf{Setup \& sampling:} We utilize the open-ended configuration from the \texttt{gold} split of the \texttt{HLE-Verified} subset, ensuring high-quality and unambiguous ground truths. We sample $N=200$ queries.
    \item \textbf{Scoring protocol:} We strictly adhere to the official HLE evaluation protocol. The agent's final output was parsed using the official LLM judge prompt routed through \texttt{GPT-5.4-nano} on the Responses API. The judge extracted the final answer from the agent's prose and returned a strict boolean verdict (\texttt{yes}/\texttt{no}) by comparing it against the ground truth.
\end{itemize}

%%%%%%
\clearpage
\section{Additional experimental results}
\label{app:results}

\begin{figure}[ht]
    \centering
    \includegraphics[width=\linewidth]{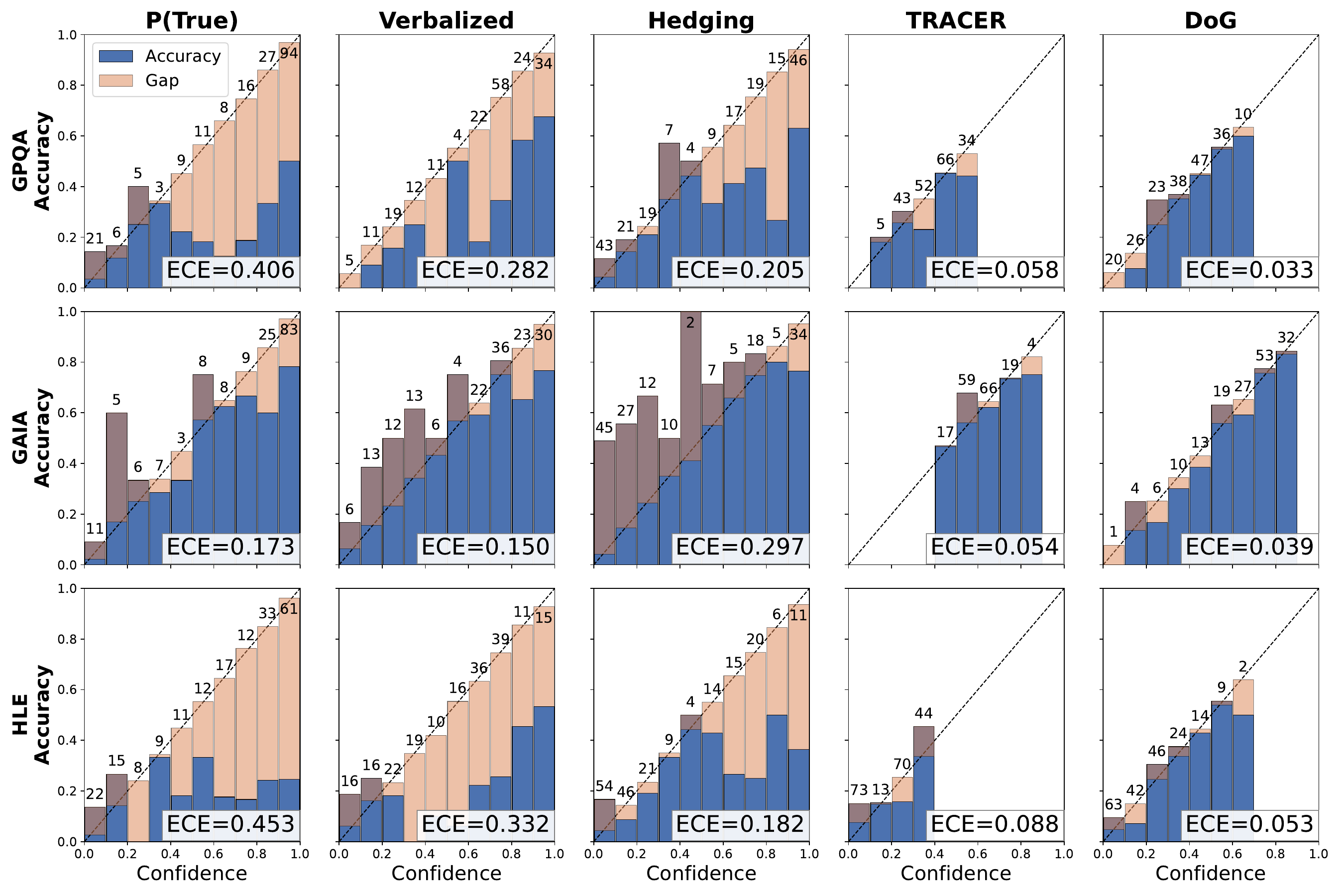}
    \caption{Comparison of methods in terms of reliability diagrams on GPQA, GAIA, and HLE benchmarks. DoG is shown for Run 2 in Table~\ref{tab:dag-variance-full}.}
    \label{fig:reliability_diagrams_all}
\end{figure}

\paragraph{Reliability diagrams.}
Figure~\ref{fig:reliability_diagrams_all} presents the reliability diagrams for all evaluated methods across the GPQA, GAIA, and HLE benchmarks. Each plot illustrates the calibration of the models by comparing confidence levels against empirical accuracy. We observe that baseline methods such as P(True) and Verbalized often exhibit significant overconfidence, as indicated by the large gaps between the bars and the identity line, resulting in higher ECE values. In contrast, TRACER and the proposed DoG method consistently show much tighter alignment with the identity line across all three benchmarks. Notably, DoG achieves the lowest ECE values in almost all cases, demonstrating superior calibration performance and more reliable confidence estimation compared to other baselines.

\paragraph{Standard deviations.}
To assess the stability and reproducibility of our results, we perform five independent DAG generation runs using the \textit{GPT-5.4-nano} agent for the three datasets.
Table~\ref{tab:dag-variance-summary} summarizes the mean and standard deviation for the ECE, Brier score, and AUROC, with detailed per-run results provided in Table~\ref{tab:dag-variance-full}.
The low standard deviations indicate that DoG maintains consistent calibration performance despite the stochastic nature of the DAG generation process.
While there are some variations, particularly in the AUROC and ECE metrics for the HLE dataset, the overall consistency suggests that the reported performance does not strongly depend on specific random seeds or executions.

\begin{table}[ht]
\centering
\small
\caption{Per-dataset calibration metrics (mean $\pm$ std) over five independent DAG generations on GPT-5.4-nano with full tools.}
\label{tab:dag-variance-summary}
\vskip 0.1in
\begin{tabular}{lccc}
\toprule
\textbf{Dataset} & \textbf{ECE} & \textbf{Brier} & \textbf{AUROC} \\
\midrule
GPQA & $0.0450 \pm 0.0119$ & $0.1954 \pm 0.0020$ & $0.7307 \pm 0.0080$ \\
HLE  & $0.0560 \pm 0.0171$ & $0.1560 \pm 0.0053$ & $0.7086 \pm 0.0281$ \\
GAIA & $0.0408 \pm 0.0080$ & $0.1935 \pm 0.0090$ & $0.7269 \pm 0.0272$ \\
\bottomrule
\end{tabular}
\end{table}

% ─── Full per-run table ────────────────────────────────────────────────────
\begin{table}[ht]
\centering
\small
\caption{Per-run calibration metrics across five independent DAG generations on GPT-5.4-nano.}
\label{tab:dag-variance-full}
\vskip 0.1in
\begin{tabular}{llccccccc}
\toprule
\textbf{Dataset} & \textbf{Metric} & \textbf{Run 1} & \textbf{Run 2} & \textbf{Run 3} & \textbf{Run 4} & \textbf{Run 5} & \textbf{Mean} & \textbf{Std} \\
\midrule
\multirow{3}{*}{GAIA}
 & ECE   & 0.0348 & 0.0390 & 0.0461 & 0.0327 & 0.0518 & 0.0408 & 0.0080 \\
 & Brier & 0.1955 & 0.1888 & 0.1988 & 0.1807 & 0.2036 & 0.1935 & 0.0090 \\
 & AUROC & 0.7200 & 0.7414 & 0.7179 & 0.7638 & 0.6914 & 0.7269 & 0.0272 \\
\midrule
\multirow{3}{*}{GPQA}
 & ECE   & 0.0538 & 0.0326 & 0.0528 & 0.0544 & 0.0315 & 0.0450 & 0.0119 \\
 & Brier & 0.1960 & 0.1954 & 0.1941 & 0.1984 & 0.1931 & 0.1954 & 0.0020 \\
 & AUROC & 0.7312 & 0.7232 & 0.7387 & 0.7219 & 0.7383 & 0.7307 & 0.0080 \\
\midrule
\multirow{3}{*}{HLE}
 & ECE   & 0.0560 & 0.0528 & 0.0389 & 0.0479 & 0.0843 & 0.0560 & 0.0171 \\
 & Brier & 0.1564 & 0.1506 & 0.1547 & 0.1539 & 0.1646 & 0.1560 & 0.0053 \\
 & AUROC & 0.7203 & 0.7401 & 0.7076 & 0.7115 & 0.6636 & 0.7086 & 0.0281 \\
\bottomrule
\end{tabular}
\end{table}

%%%%%%
\paragraph{Robustness of ECE to the estimator.}
\label{app:ece_estimators}
Table~\ref{tab:main} uses the standard equal-width ECE with $M=10$ bins. To check that our conclusions do not depend on this choice, we recompute ECE from per-task predictions with equal-width binning (5, 10, 15, and 20 bins), equal-mass (adaptive) binning (10 and 15 bins)~\citep{nixon2020measuring}, and the debiased $\ell_1$ estimator \citep[Appendix~G]{kumar2019verified} with 15 equal-mass bins (Gaussian approximation, 4{,}000 Monte Carlo samples). As in Table~\ref{tab:main}, DoG values are means over 5 runs, and baselines are single runs. HTC is taken from its original paper without per-task scores, so we cannot recompute it.

\begin{table}[ht]
\centering
\caption{ECE under different estimators. EW-$k$: equal-width with $k$ bins (EW-10 is used in Table~\ref{tab:main}); EM-$k$: equal-mass with $k$ bins; $\ell_1$-deb.: debiased $\ell_1$ ECE with 15 equal-mass bins. DoG values are means $\pm$ standard deviations over 5 runs. \textbf{Bold}: best; \underline{underline}: second best.}
\label{tab:ece_estimators}
\vskip 0.1in
\resizebox{\textwidth}{!}{
\begin{tabular}{ll ccccccc}
\toprule
\textbf{Dataset} & \textbf{Method} & EW-5 & EW-10 & EW-15 & EW-20 & EM-10 & EM-15 & $\ell_1$-deb. \\
\midrule
\multirow{5}{*}{GPQA} & P(True) & 0.405 & 0.406 & 0.414 & 0.414 & 0.394 & 0.396 & 0.391 \\
 & Verbalized & 0.282 & 0.282 & 0.282 & 0.282 & 0.288 & 0.282 & 0.269 \\
 & Hedging & 0.196 & 0.205 & 0.205 & 0.212 & 0.188 & 0.200 & 0.178 \\
 & TRACER & \textbf{0.036} & \underline{0.058} & \textbf{0.065} & \underline{0.088} & \underline{0.086} & \underline{0.089} & \textbf{0.035} \\
 & DoG (ours) & \underline{0.040}{\scriptsize$\pm$.007} & \textbf{0.045}{\scriptsize$\pm$.011} & \textbf{0.065}{\scriptsize$\pm$.015} & \textbf{0.066}{\scriptsize$\pm$.006} & \textbf{0.053}{\scriptsize$\pm$.012} & \textbf{0.080}{\scriptsize$\pm$.009} & \underline{0.038}{\scriptsize$\pm$.015} \\
\midrule
\multirow{5}{*}{GAIA} & P(True) & 0.165 & 0.173 & 0.176 & 0.189 & 0.161 & 0.162 & 0.136 \\
 & Verbalized & 0.137 & 0.150 & 0.167 & 0.164 & 0.158 & 0.171 & 0.153 \\
 & Hedging & 0.297 & 0.297 & 0.299 & 0.310 & 0.296 & 0.294 & 0.282 \\
 & TRACER & \underline{0.053} & \underline{0.054} & \textbf{0.066} & \textbf{0.064} & \underline{0.082} & \underline{0.108} & \underline{0.062} \\
 & DoG (ours) & \textbf{0.030}{\scriptsize$\pm$.007} & \textbf{0.041}{\scriptsize$\pm$.007} & \underline{0.067}{\scriptsize$\pm$.010} & \underline{0.094}{\scriptsize$\pm$.018} & \textbf{0.081}{\scriptsize$\pm$.010} & \textbf{0.095}{\scriptsize$\pm$.025} & \textbf{0.049}{\scriptsize$\pm$.032} \\
\midrule
\multirow{5}{*}{HLE} & P(True) & 0.453 & 0.453 & 0.463 & 0.463 & 0.447 & 0.444 & 0.438 \\
 & Verbalized & 0.332 & 0.332 & 0.332 & 0.336 & 0.335 & 0.331 & 0.322 \\
 & Hedging & 0.154 & 0.182 & 0.179 & 0.200 & 0.198 & 0.219 & 0.208 \\
 & TRACER & \underline{0.036} & \underline{0.088} & \underline{0.084} & \underline{0.099} & \underline{0.104} & \underline{0.105} & \underline{0.074} \\
 & DoG (ours) & \textbf{0.022}{\scriptsize$\pm$.004} & \textbf{0.056}{\scriptsize$\pm$.015} & \textbf{0.061}{\scriptsize$\pm$.006} & \textbf{0.080}{\scriptsize$\pm$.015} & \textbf{0.069}{\scriptsize$\pm$.016} & \textbf{0.093}{\scriptsize$\pm$.020} & \textbf{0.064}{\scriptsize$\pm$.027} \\
\bottomrule
\end{tabular}
}
\end{table}

Across all 21 (benchmark, estimator) cells, DoG's ECE is lower than that of every zero-shot baseline. DoG ranks first in 17 cells and second in the other 4, each time behind TRACER only. In 3 of these 4 cells, the gap is within DoG's 5-run standard deviation. Thus, the ranking in Table~\ref{tab:main} is not an artifact of the 10-bin choice.

\paragraph{Comparison of calibration performance for generally optimized methods.}

While all three agent-specific confidence calibration methods (TRACER, HTC, and DoG) can achieve high calibration performance on a specific target domain through careful hyperparameter tuning, a crucial metric for real-world applicability is the ability to maintain this performance across a wide range of domains without requiring domain-specific adjustments. Table~\ref{tab:general_auroc} compares how well these methods rank trajectories (AUROC) across three diverse benchmarks (GAIA, GPQA, and HLE) when configured with a single, universally optimized set of hyperparameters (denoted as ``general'' weights).

\begin{table}[ht]
\vskip -0.1in
\centering
\caption{Calibration results across benchmarks of generally optimized confidence estimation methods.}
\label{tab:general_auroc}
% \footnotesize
\vskip 0.1in
\small
\begin{tabular}{llc}
\toprule
\textbf{Benchmark} & \textbf{Method} & \textbf{AUROC} $\uparrow$ \\ 
\midrule
{GAIA} 
 & TRACER (general) & 0.538 \\
 & HTC (general) & \underline{0.643} \\
 \cmidrule{2-3}
 & \textbf{DoG (general)} & \textbf{0.704} \\ 
\midrule

{GPQA} 
 & TRACER (general) & \underline{0.603} \\
 & HTC (general) & 0.581 \\
 \cmidrule{2-3}
 & \textbf{DoG (general)} & \textbf{0.719} \\
\midrule

{HLE} 
 & TRACER (general) & \underline{0.605} \\
 & HTC (general) & 0.521 \\
 \cmidrule{2-3}
 & \textbf{DoG (general)} & \textbf{0.642} \\
\bottomrule
\end{tabular}
\end{table}

As shown in the results, existing baselines exhibit significant inconsistencies across domains.
TRACER performs poorly on GAIA (0.538), while HTC suffers severe performance drops on GPQA (0.581) and HLE (0.521).
In contrast, DoG outperforms the baselines across all evaluated benchmarks using the exact same general weights.
By achieving the highest AUROC scores on GAIA (0.704), GPQA (0.719), and HLE (0.642), DoG ranks trajectories better than the baselines in every domain with a single set of weights.
This table covers ranking only. Absolute calibration does not carry over across domains in the same way, as Appendix~\ref{app:transfer} shows.

\paragraph{Comparison with non-DAG features.}
\label{app:non_dag}
Unlike the LOO ablation in Section~\ref{sec:experiments:ablation}, which keeps the graph, Table~\ref{tab:non_dag} compares DoG with feature sets that need no graph, all fit with the same calibrator under nested cross-validation. They are eight trajectory statistics such as step count and failed retrievals, the same five semantic judgments elicited as a flat list, and DoG without its three topology features. DoG has the best Brier score and AUROC on every benchmark. Under a paired bootstrap over tasks, its AUROC lead is significant against trajectory statistics on all three benchmarks ($p \le 0.003$), against the flat judgments on GAIA, and against DoG without topology on GAIA and GPQA ($p < 0.02$). The graph does not lower ECE, however. Withholding the three topology features together lowers mean ECE on all three benchmarks, unlike the one-at-a-time drops in Table~\ref{tab:loo-features}, which use a different protocol. Trajectory statistics reach the lowest ECE on HLE only by predicting the base rate (AUROC 0.50). Node-level semantic judgments thus carry much of the calibration signal, while the graph structure mainly adds discrimination.

\begin{table}[ht]
\centering
\caption{DoG against feature sets that need no graph, all fit with the same calibrator under the nested cross-validation of Appendix~\ref{app:transfer} (means over five Stage-1 runs). The DoG row therefore differs from Table~\ref{tab:main}. \textbf{Bold} and \underline{underline} denote the best and second-best values in each column.}
\label{tab:non_dag}
\vskip 0.1in
\footnotesize
\setlength{\tabcolsep}{4pt}
\begin{tabular}{l ccc ccc ccc}
\toprule
\textbf{Features} & \multicolumn{3}{c}{\textbf{GPQA}} & \multicolumn{3}{c}{\textbf{GAIA}} & \multicolumn{3}{c}{\textbf{HLE}} \\
\cmidrule(lr){2-4} \cmidrule(lr){5-7} \cmidrule(lr){8-10}
 & ECE $\downarrow$ & Brier $\downarrow$ & AUROC $\uparrow$ & ECE $\downarrow$ & Brier $\downarrow$ & AUROC $\uparrow$ & ECE $\downarrow$ & Brier $\downarrow$ & AUROC $\uparrow$ \\
\midrule
Trajectory statistics & \underline{0.044} & 0.225 & 0.622 & 0.106 & 0.229 & 0.546 & \textbf{0.009} & 0.174 & 0.503 \\
Flat judgments & \textbf{0.037} & \underline{0.201} & \underline{0.695} & 0.059 & 0.212 & 0.651 & 0.047 & 0.167 & 0.632 \\
DoG w/o topology & 0.048 & 0.207 & 0.676 & \textbf{0.036} & \underline{0.201} & \underline{0.669} & \underline{0.042} & \underline{0.163} & \underline{0.658} \\
\textbf{DoG (ours)} & 0.053 & \textbf{0.197} & \textbf{0.728} & \underline{0.052} & \textbf{0.195} & \textbf{0.721} & 0.046 & \textbf{0.160} & \textbf{0.686} \\
\bottomrule
\end{tabular}
\end{table}

\paragraph{Best-of-4 selection details.}
\label{app:bestofn}
We run the GPT-5.4-nano all-tools agent four more times on each of the 165 GAIA tasks, which gives 660 new trajectories. We build their DAGs with the same prompt as in the main experiments (no parse failures) and score them with one calibrator fit on the 165 original GAIA trajectories with $C=0.07$, which is also the median value that nested cross-validation selects on GAIA. No label from the new rollouts is used to fit or tune this calibrator. The new rollouts cover the same tasks as the calibration pool, because the 165 GAIA validation tasks are the only ones with public answers. They are, however, shorter (7.5 vs.\ 9.7 steps on average) and less accurate (0.465 vs.\ 0.642) than the original trajectories. For voting, we lowercase each answer and strip non-alphanumeric characters. Three rollouts with an empty answer are scored as incorrect and do not vote.

Table~\ref{tab:bestofn_patterns} breaks the results down by vote pattern. Agreement carries most of the signal. A unanimous answer is correct in 80\% of tasks, a 3--1 majority in 52\%, and a 2--1--1 plurality in 29\%. DoG argmax can override the majority, and this costs accuracy on 3--1 and 2--1--1 splits. DoG-weighted voting never overrides a strict plurality in these runs, so it matches majority voting on every untied task. On the 39 tied tasks, it picks a correct answer in 12, against 7.1 expected at random. A correct answer is among the tied ones in 18 of these tasks, so 6 remain unrecovered.

DoG scores rank rollouts well across tasks but bunch together within a task. Pooled over the new rollouts, their AUROC is 0.743. Within a task, the standard deviation of the four scores is 0.085 on average, against 0.180 over all rollouts, and a correct rollout outscores an incorrect rollout of the same task in only 107 of the 177 such pairs (60\%). Because the new rollouts are less accurate than the calibration pool, the scores are also too high in level (mean score 0.62 against an accuracy of 0.47, with ECE 0.153). Selection uses only the ranking within each task, so this shift in level does not affect it.

\begin{table}[ht]
\centering
\caption{Best-of-4 accuracy on GAIA by vote pattern, i.e., the number of rollouts that share each distinct answer. ``All distinct'' includes 2 tasks with empty answers. Majority vote breaks ties at random (scored in expectation).}
\label{tab:bestofn_patterns}
\vskip 0.1in
\small
\begin{tabular}{lcccccc}
\toprule
\textbf{Vote pattern} & \textbf{Tasks} & \textbf{Single} & \textbf{DoG Argmax} & \textbf{Majority} & \textbf{DoG-Weighted} & \textbf{Oracle} \\
\midrule
4 (unanimous)      & 64  & 0.797 & 0.797 & 0.797 & 0.797 & 0.797 \\
3--1               & 31  & 0.419 & 0.355 & 0.516 & 0.516 & 0.645 \\
2--1--1            & 31  & 0.194 & 0.226 & 0.290 & 0.290 & 0.484 \\
2--2 (tie)         & 13  & 0.346 & 0.462 & 0.346 & 0.385 & 0.692 \\
All distinct (tie) & 26  & 0.087 & 0.231 & 0.099 & 0.269 & 0.346 \\
\midrule
All                & 165 & 0.465 & 0.491 & 0.504 & 0.533 & 0.630 \\
\bottomrule
\end{tabular}
\end{table}

%%%%%
\clearpage
\section{Robustness under distribution shift}
\label{app:transfer}

Tables~\ref{tab:model_compatibility} and~\ref{tab:tool_compatibility} fit a separate calibrator in each setting. Here we fit it on one setting and apply it unchanged to another, along three axes, namely benchmark, backbone, and tool regime. For each source, we choose $C$ by 5-fold cross-validation on the source alone, fit one calibrator on all source trajectories, and apply it to the target without using any target label. Diagonal cells are in-domain out-of-fold estimates under nested cross-validation (outer 10-fold, repeated twice). As in Table~\ref{tab:main}, the benchmark axis averages five DAG regenerations. The backbone and tool axes use one DAG set per agent, so their GPT-5.4-nano, GAIA, all-tools cell differs slightly (in-domain ECE 0.039 vs.\ 0.052). Trajectories without a correctness label or a parsable DAG are excluded. Because of these choices, the in-domain values here differ from those in Tables~\ref{tab:main}, \ref{tab:model_compatibility}, and~\ref{tab:tool_compatibility}.

The ranking transfers. Mean AUROC changes from the in-domain value by only $-0.007$, $-0.017$, and $-0.008$ on the three axes (Tables~\ref{tab:transfer_dataset}--\ref{tab:transfer_tool}). Absolute calibration does not. Mean ECE rises from 0.050 to 0.198, from 0.071 to 0.121, and from 0.045 to 0.247, and the rise follows the gap in base accuracy between source and target. GPQA and HLE, the closest pair in accuracy (0.355 and 0.221), transfer with the lowest ECE (0.061 and 0.085). The worst cell is all tools to no tools (0.483), the pair furthest apart in accuracy (0.642 and 0.064). The transfer results reported for HTC in its original paper show a similar rise in ECE across benchmarks (from 0.092 to 0.242), but HTC loses far more ranking, with mean AUROC falling from 0.679 to 0.567, against 0.712 to 0.705 for DoG.

Because the intercept $b$ absorbs the base rate of the calibration pool (Section~\ref{sec:method:calibration}), we also freeze the source's scaler and feature weights and refit only $b$ on the target, fitting it on training folds and scoring held-out folds. This single parameter closes 93\%, 79\%, and 79\% of the zero-shot ECE gap on the three axes and leaves AUROC essentially unchanged. The fitted shift in $b$ tracks the gap in logit base accuracy (correlations of 0.91, 0.68, and 0.97), and 8 target labels already cut mean ECE from 0.205 to 0.099 across benchmarks. The refit is not free, since 5 of the 42 backbone cells get worse by up to 0.029. More importantly, it uses target labels, so it is a lightweight adaptation rather than zero-shot calibration. We therefore claim robustness only for per-setting calibration and zero-shot ranking, and treat zero-shot calibration as a limitation (Section~\ref{sec:conclusion}).

\begin{table}[ht]
\centering
\caption{Transfer across benchmarks (GPT-5.4-nano, all tools). Rows are the source the calibrator is fit on, and columns are the target. Diagonal cells (italic) are in-domain. DoG values are means over five DAG regenerations, with standard deviations for the zero-shot cells. $^{\dagger}$HTC values are copied from its original paper~\citep{zhang2026agenticconfidencecalibration}, whose base LLM and base accuracy differ from ours.}
\label{tab:transfer_dataset}
\vskip 0.1in
\small
\begin{tabular}{lccc}
\toprule
Fit $\downarrow$ / Eval $\rightarrow$ & GAIA & GPQA & HLE \\
Base accuracy & 0.642 & 0.355 & 0.221 \\
\midrule
\multicolumn{4}{l}{\textit{DoG, ECE $\downarrow$, zero-shot}} \\
GAIA & \textit{0.052{\scriptsize$\pm$.010}} & 0.220{\scriptsize$\pm$.055} & 0.195{\scriptsize$\pm$.079} \\
GPQA & 0.313{\scriptsize$\pm$.030} & \textit{0.053{\scriptsize$\pm$.020}} & 0.061{\scriptsize$\pm$.015} \\
HLE & 0.317{\scriptsize$\pm$.027} & 0.085{\scriptsize$\pm$.028} & \textit{0.046{\scriptsize$\pm$.011}} \\
\midrule
\multicolumn{4}{l}{\textit{DoG, ECE $\downarrow$, after refitting $b$}} \\
GAIA & \textit{0.052} & 0.056 & 0.054 \\
GPQA & 0.080 & \textit{0.053} & 0.050 \\
HLE & 0.048 & 0.079 & \textit{0.046} \\
\midrule
\multicolumn{4}{l}{\textit{DoG, AUROC $\uparrow$, zero-shot}} \\
GAIA & \textit{0.721{\scriptsize$\pm$.028}} & 0.692{\scriptsize$\pm$.024} & 0.703{\scriptsize$\pm$.036} \\
GPQA & 0.703{\scriptsize$\pm$.032} & \textit{0.728{\scriptsize$\pm$.006}} & 0.699{\scriptsize$\pm$.041} \\
HLE & 0.720{\scriptsize$\pm$.027} & 0.711{\scriptsize$\pm$.016} & \textit{0.686{\scriptsize$\pm$.023}} \\
\midrule
\multicolumn{4}{l}{\textit{HTC$^{\dagger}$, ECE $\downarrow$, zero-shot}} \\
GAIA & \textit{0.142} & 0.135 & 0.387 \\
GPQA & 0.134 & \textit{0.102} & 0.233 \\
HLE & 0.297 & 0.268 & \textit{0.031} \\
\bottomrule
\end{tabular}
\end{table}

\begin{table}[ht]
\centering
\caption{Zero-shot transfer across backbones (GAIA, all tools). Rows are the source and columns the target. Diagonal cells (italic) are in-domain, and the last column averages the six off-diagonal cells of each row. Columns abbreviate GPT-5.4-nano (nano), Claude-opus-4.7 (Opus), Claude-haiku-4.5 (Haiku), Gemini-3.1-pro (Pro), Gemini-3.1-flash-lite (Flash-lite), and Qwen-3.5-35B-A3B (Qwen).}
\label{tab:transfer_model}
\vskip 0.1in
\footnotesize
\begin{tabular}{lcccccccc}
\toprule
Fit $\downarrow$ / Eval $\rightarrow$ & GPT-5.4 & nano & Opus & Haiku & Pro & Flash-lite & Qwen & Off-diag. \\
Base accuracy & 0.636 & 0.642 & 0.733 & 0.681 & 0.755 & 0.561 & 0.600 & \\
\midrule
\multicolumn{9}{l}{\textit{ECE $\downarrow$}} \\
GPT-5.4 & \textit{0.094} & 0.035 & 0.055 & 0.079 & 0.057 & 0.171 & 0.145 & 0.090 \\
nano & 0.088 & \textit{0.039} & 0.160 & 0.099 & 0.088 & 0.153 & 0.093 & 0.113 \\
Opus & 0.047 & 0.054 & \textit{0.054} & 0.097 & 0.049 & 0.231 & 0.087 & 0.094 \\
Haiku & 0.072 & 0.083 & 0.086 & \textit{0.081} & 0.079 & 0.207 & 0.161 & 0.115 \\
Pro & 0.112 & 0.138 & 0.075 & 0.167 & \textit{0.046} & 0.158 & 0.117 & 0.128 \\
Flash-lite & 0.200 & 0.170 & 0.182 & 0.207 & 0.165 & \textit{0.096} & 0.131 & 0.176 \\
Qwen & 0.137 & 0.118 & 0.149 & 0.153 & 0.082 & 0.126 & \textit{0.087} & 0.128 \\
\midrule
\multicolumn{9}{l}{\textit{AUROC $\uparrow$}} \\
GPT-5.4 & \textit{0.685} & 0.681 & 0.728 & 0.679 & 0.651 & 0.708 & 0.618 & 0.677 \\
nano & 0.742 & \textit{0.696} & 0.725 & 0.709 & 0.553 & 0.561 & 0.715 & 0.667 \\
Opus & 0.715 & 0.686 & \textit{0.709} & 0.680 & 0.658 & 0.670 & 0.689 & 0.683 \\
Haiku & 0.719 & 0.690 & 0.718 & \textit{0.648} & 0.493 & 0.516 & 0.521 & 0.610 \\
Pro & 0.734 & 0.659 & 0.699 & 0.652 & \textit{0.690} & 0.713 & 0.701 & 0.693 \\
Flash-lite & 0.717 & 0.637 & 0.731 & 0.637 & 0.665 & \textit{0.697} & 0.679 & 0.678 \\
Qwen & 0.730 & 0.698 & 0.681 & 0.694 & 0.581 & 0.624 & \textit{0.670} & 0.668 \\
\bottomrule
\end{tabular}
\end{table}

\begin{table}[ht]
\centering
\caption{Transfer across tool regimes (GPT-5.4-nano, GAIA). Rows are the source and columns the target. Diagonal cells (italic) are in-domain.}
\label{tab:transfer_tool}
\vskip 0.1in
\small
\begin{tabular}{lccc}
\toprule
Fit $\downarrow$ / Eval $\rightarrow$ & All tools & Basic tools & No tools \\
Base accuracy & 0.642 & 0.280 & 0.064 \\
\midrule
\multicolumn{4}{l}{\textit{ECE $\downarrow$, zero-shot}} \\
All tools & \textit{0.039} & 0.326 & 0.483 \\
Basic tools & 0.228 & \textit{0.067} & 0.079 \\
No tools & 0.296 & 0.073 & \textit{0.029} \\
\midrule
\multicolumn{4}{l}{\textit{ECE $\downarrow$, after refitting $b$}} \\
All tools & \textit{0.039} & 0.137 & 0.070 \\
Basic tools & 0.078 & \textit{0.067} & 0.038 \\
No tools & 0.150 & 0.054 & \textit{0.029} \\
\midrule
\multicolumn{4}{l}{\textit{AUROC $\uparrow$, zero-shot}} \\
All tools & \textit{0.696} & 0.813 & 0.877 \\
Basic tools & 0.705 & \textit{0.831} & 0.886 \\
No tools & 0.682 & 0.840 & \textit{0.899} \\
\bottomrule
\end{tabular}
\end{table}

%%%%%
\clearpage
\section{Fidelity of the constructed DAGs}
\label{app:dag_fidelity}

DoG's features depend on a DAG built by an LLM. We therefore check how reliable these DAGs are at three levels: structural validity, stability across construction choices, and semantic correctness judged by a human. Agent trajectories are held fixed throughout.

\paragraph{Structural validity.}
For each benchmark, we build 15 DAG sets that vary the construction (repeated calls, prompt templates, and DAG builders). Table~\ref{tab:dag_structural} reports three checks: the output parses into a graph, the graph is acyclic, and the answer node resolves to a valid node. All three checks pass in at least 96.9\% of cases.

\begin{table}[ht]
\centering
\small
\caption{Structural checks of the constructed DAGs (min--max over 15 DAG sets per benchmark).}
\label{tab:dag_structural}
\vskip 0.1in
\begin{tabular}{lccc}
\toprule
\textbf{Check} & \textbf{GPQA} & \textbf{GAIA} & \textbf{HLE} \\
\midrule
Valid parse & 98.5--100\% & 98.2--100\% & 99.5--100\% \\
Acyclic graph & 99.5--100\% & 98.2--100\% & 99.5--100\% \\
Answer node resolves & 97.4--100\% & 98.8--100\% & 96.9--100\% \\
\bottomrule
\end{tabular}
\end{table}

\paragraph{Stability of the Answer Chain.}
Free-form nodes cannot be matched one-to-one across DAGs. We therefore map each Answer Chain back to the trajectory steps it comes from, and report the mean pairwise Jaccard similarity between these step sets. We vary one factor at a time: repeated calls (5 runs), the prompt template (original vs.\ redesigned), and the DAG builder (the agent's own model and five external models). Table~\ref{tab:dag_stability} shows the results.

\begin{table}[ht]
\centering
\small
\caption{Stability of the Answer Chain: mean pairwise Jaccard similarity between trajectory-step sets.}
\label{tab:dag_stability}
\vskip 0.1in
\begin{tabular}{lccc}
\toprule
\textbf{Variation} & \textbf{GPQA} & \textbf{GAIA} & \textbf{HLE} \\
\midrule
Repeated calls (5 runs) & 0.927 & 0.723 & 0.881 \\
Prompt template (original vs.\ redesigned) & 0.916 & 0.693 & 0.850 \\
DAG builder (self + 5 external) & 0.794 & 0.617 & 0.721 \\
\bottomrule
\end{tabular}
\end{table}

Answer Chains are most stable across repeated calls and least stable across builders. GAIA, which has the longest trajectories, is the least stable benchmark.

\paragraph{Human validation.}
Structural checks cannot tell whether an edge reflects a real dependency in the trajectory. We therefore ask a human to judge the edges directly. Specifically, one of the authors labeled the edges of 54 tasks (18 per benchmark), blind to correctness labels and DoG confidence. For each benchmark, 9 tasks are \emph{contested}: those with the lowest mean pairwise Jaccard between the Answer Chains (as trajectory-step sets) of the six DAG builders. The other 9 tasks are drawn at random. This gives 176 edges from random tasks and 127 edges from contested tasks.

The annotator judges whether the trajectory record supports each edge, not whether the claims are scientifically correct. Thus, an edge between two wrong claims is still justified if the record shows the dependency. Each edge receives one of four labels. \emph{Justified}: the record supports the dependency. \emph{Wrong relation}: the nodes are related, but the edge type is wrong (e.g., \textit{Supports} where the parent contradicts the child). \emph{Unsupported}: the record shows no such dependency. \emph{Not verifiable}: the shown excerpt is not enough to decide (e.g., the observation is truncated). An edge without a type label is justified if any dependency holds.

\begin{table}[ht]
\centering
\small
\caption{Human validation of DAG edges (\% of edges in each sample).}
\label{tab:dag_human}
\vskip 0.1in
\begin{tabular}{lccccc}
\toprule
\textbf{Sample} & \textbf{Edges} & \textbf{Justified} & \textbf{Wrong relation} & \textbf{Unsupported} & \textbf{Not verifiable} \\
\midrule
Random & 176 & 88.6 & 1.1 & 8.0 & 2.3 \\
Contested & 127 & 75.6 & 4.7 & 14.2 & 5.5 \\
\bottomrule
\end{tabular}
\end{table}

The annotator judges 88.6\% of random edges and 75.6\% of contested edges as justified. Contested tasks score lower, as expected, since they are chosen for builder disagreement. Wrong relations are rare (1.1\% and 4.7\%), so most errors are unsupported links rather than wrong edge types. The annotator also corrects each Answer Chain by hand. Matching the original chains to these corrected chains node by node gives a mean Jaccard similarity of 0.85, 0.89, and 0.89 on GPQA, GAIA, and HLE.

\paragraph{Choice of DAG builder.}
By default, the agent's own model builds the DAG, so it might simply confirm its own reasoning. To test this, Table~\ref{tab:dag_builders} keeps the GPT-5.4-nano trajectories fixed and replaces the builder with five other LLMs. Self-construction shows no systematic advantage or disadvantage: the agent's own model ranks between first and fourth of the six builders on every metric. Changing the builder can still improve discrimination. Gemini-3.1-pro gives the highest AUROC and the lowest Brier score on all three benchmarks, although its ECE is higher than that of self-construction. Thus, self-construction is a practical default, and the builder can be replaced when more discrimination is needed.

\begin{table}[ht]
\centering
\caption{DoG with different DAG builders on fixed GPT-5.4-nano trajectories, fit under the nested cross-validation of Appendix~\ref{app:transfer}. \textbf{Bold} and \underline{underline} denote the best and second-best values in each column.}
\label{tab:dag_builders}
\vskip 0.1in
\footnotesize
\setlength{\tabcolsep}{4pt}
\begin{tabular}{l ccc ccc ccc}
\toprule
\textbf{DAG builder} & \multicolumn{3}{c}{\textbf{GPQA}} & \multicolumn{3}{c}{\textbf{GAIA}} & \multicolumn{3}{c}{\textbf{HLE}} \\
\cmidrule(lr){2-4} \cmidrule(lr){5-7} \cmidrule(lr){8-10}
 & ECE $\downarrow$ & Brier $\downarrow$ & AUROC $\uparrow$ & ECE $\downarrow$ & Brier $\downarrow$ & AUROC $\uparrow$ & ECE $\downarrow$ & Brier $\downarrow$ & AUROC $\uparrow$ \\
\midrule
GPT-5.4-nano (self) & \underline{0.053} & 0.197 & 0.728 & \textbf{0.052} & 0.195 & 0.721 & 0.046 & 0.160 & 0.686 \\
\midrule
GPT-5.4 & 0.056 & \underline{0.186} & \underline{0.763} & 0.071 & 0.208 & 0.689 & \underline{0.036} & 0.158 & 0.707 \\
Claude-opus-4.7 & \textbf{0.043} & 0.189 & 0.744 & \underline{0.054} & \underline{0.192} & \underline{0.726} & 0.038 & \underline{0.151} & \underline{0.737} \\
Claude-haiku-4.5 & 0.059 & 0.211 & 0.675 & 0.067 & 0.198 & 0.719 & \textbf{0.033} & 0.168 & 0.628 \\
Gemini-3.1-pro & 0.062 & \textbf{0.154} & \textbf{0.828} & 0.079 & \textbf{0.182} & \textbf{0.772} & 0.061 & \textbf{0.119} & \textbf{0.849} \\
Gemini-3.1-flash-lite & 0.080 & 0.201 & 0.717 & 0.071 & 0.218 & 0.594 & 0.048 & 0.166 & 0.637 \\
\bottomrule
\end{tabular}
\end{table}

Overall, the DAGs are not error-free: 8.0\% of random edges are unsupported, and our validation uses a single annotator. However, DoG is computed on these same DAGs and still outperforms TRACER in all nine cells and HTC in seven of nine (Table~\ref{tab:main}). Thus, reconstruction errors do not prevent the DAGs from giving a useful calibration signal. We discuss this as a limitation in Section~\ref{sec:conclusion}.

%%%%%
\clearpage
\section{Cost analysis}
\label{app:cost_analysis}

In this section, we provide a detailed cost-performance analysis of the DoG framework compared to the trajectory-level Verbalized Confidence baseline. The evaluation is conducted on the \texttt{GPT-5.4-nano} agent under the \texttt{Full Tool} regime across GAIA, GPQA, and HLE datasets.

\paragraph{Cost calculation.}
Because both the baseline and DoG operate post-hoc on the exact same frozen trajectories, the rollout cost is identical across methods (e.g., $\sim\$0.029$ per task for GAIA).
Therefore, we strictly compare the \textit{calibration overhead}, i.e., the cost of the LLM calls required to estimate confidence.
Costs are calculated using the official API pricing for \texttt{GPT-5.4-nano}: $\$0.20$ per 1M input tokens, $\$0.02$ per 1M cached input tokens, and $\$1.25$ per 1M output tokens.
Crucially, the cost for DoG represents the one-time Stage-1 DAG extraction cost, since the Stage-2 logistic regression inference incurs zero additional LLM API costs.
DoG's metrics in Table~\ref{tab:cost_performance} are the five-run means of Table~\ref{tab:main}, and its cost is averaged over the same five runs.

\paragraph{Bounded cost vs. length-dependent scaling.}
As shown in Table~\ref{tab:cost_performance}, the calibration cost for the Verbalized Confidence fluctuates by a factor of $\sim 5.6\times$ (from $\$0.0005$ on GPQA to $\$0.0028$ on GAIA) because the entire trajectory must be passed into the prompt.
In contrast, DoG's cost stays nearly constant at $\$0.0023$--$\$0.0024$ per task across datasets, because the DAG parsing prompt truncates overly long observations and enforces a bounded output schema.
Consequently, the relative cost advantage of DoG grows rapidly as the trajectory becomes longer.

\begin{table}[ht]
\centering
\caption{Cost-performance trade-off between Verbalized Confidence and DoG.
The table explicitly details the absolute cost difference ($\Delta$ Cost) alongside the resulting absolute and relative performance improvements ($\Delta$).
ECE and Brier score are lower-is-better ($\downarrow$).
AUROC is higher-is-better ($\uparrow$).}
\label{tab:cost_performance}
\vskip 0.1in
\resizebox{\textwidth}{!}{
\begin{tabular}{l | ccc | ccc | ccc | ccc}
\toprule
\multirow{2}{*}{\textbf{Dataset}} & \multicolumn{3}{c|}{\textbf{Calibration Cost (\$/task)}} & \multicolumn{3}{c|}{\textbf{ECE} $\downarrow$} & \multicolumn{3}{c|}{\textbf{Brier} $\downarrow$} & \multicolumn{3}{c}{\textbf{AUROC} $\uparrow$} \\
\cmidrule(lr){2-4} \cmidrule(lr){5-7} \cmidrule(lr){8-10} \cmidrule(lr){11-13}
 & Verb. & DoG & $\Delta$ & Verb. & DoG & $\Delta$ (\%) & Verb. & DoG & $\Delta$ & Verb. & DoG & $\Delta$ \\
\midrule
\textbf{GAIA} & \$0.0028 & \$0.0023 & \textbf{-\$0.0005} & 0.150 & 0.041 & \textbf{-72.7\%} & 0.235 & 0.194 & \textbf{-0.041} & 0.655 & 0.727 & \textbf{+0.072} \\
\textbf{GPQA} & \$0.0005 & \$0.0023 & \textbf{+\$0.0018} & 0.282 & 0.045 & \textbf{-84.0\%} & 0.287 & 0.195 & \textbf{-0.092} & 0.729 & 0.731 & \textbf{+0.002} \\
\textbf{HLE}  & \$0.0008 & \$0.0024 & \textbf{+\$0.0016} & 0.332 & 0.056 & \textbf{-83.1\%} & 0.290 & 0.156 & \textbf{-0.134} & 0.637 & 0.709 & \textbf{+0.072} \\
\bottomrule
\end{tabular}
}
\end{table}

\paragraph{Cost-performance trade-offs.}
The $\Delta$ columns in Table~\ref{tab:cost_performance} clearly illustrate two distinct regimes:
\begin{itemize}[leftmargin=*, topsep=2pt, itemsep=2pt]
    \item \textbf{Cost reduction with performance gains on long trajectories (GAIA):} For tasks requiring extensive tool use, DoG costs less than the baseline. This saves $\$0.0005$ per task while reducing ECE by 72.7\% ($-0.109$), lowering the Brier score, and increasing AUROC by 0.072.
    \item \textbf{Small premium on short trajectories (GPQA / HLE):} On datasets with shorter traces, DoG costs about \$0.0016--\$0.0018 more per task, while reducing ECE by 83.1\% to 84.0\% and lowering the Brier score.
\end{itemize}

%%%%%%%%%

%%%%%%%%%
\clearpage
\section{Detailed formulation of DAG features}
\label{app:features}

In Section~\ref{sec:method:calibration}, we introduce the 8-dimensional feature vector $x \in \mathbb{R}^8$ extracted from the DAG $\mathcal{G} = (\mathcal{V}, \mathcal{E})$. Here, we provide the exact mathematical formulations and extraction criteria for these features. Let $\mathcal{A}(v_a)$ denote the ancestor set of the answer node $v_a$ (i.e., the Answer Chain), which includes $v_a$ itself. If the answer node does not resolve to a valid node, we treat all nodes as orphans.

\subsection{Graph-level features}
These features capture the topological geometry and the global state of the agent's exploration.

\paragraph{$x_1$: Chain-Restricted Weakest Link.}
This feature measures the true informational bottleneck by finding the shortest tool observation strictly within the Answer Chain. Let $\text{obs}(v)$ be the set of observation strings associated with node $v$, and $|o|$ be the character length of the observation $o$.
\begin{equation}
    x_1 = \min_{v \in \mathcal{A}(v_a)} \min_{o \in \text{obs}(v)} \log(1 + |o|)
\end{equation}
\textit{Note: If the Answer Chain contains no tool observations, it falls back to the trajectory-wide minimum.}

\paragraph{$x_2$: Orphan Count.}
The absolute number of nodes that do not contribute to the final answer. These represent exploratory dead-ends.
\begin{equation}
    x_2 = |\mathcal{V}| - |\mathcal{A}(v_a)|
\end{equation}

\paragraph{$x_3$: Orphan Ratio.}
The proportion of the graph that consists of orphan nodes, quantifying the agent's disorientation.
\begin{equation}
    x_3 = \frac{|\mathcal{V}| - |\mathcal{A}(v_a)|}{|\mathcal{V}|}
\end{equation}

%%%
\subsection{Node-level features}
These features aggregate the localized epistemic health evaluations across the nodes. We use the indicator function $\mathbf{1}[\cdot]$ to count semantic conditions evaluated by the calibrator LLM.

\paragraph{$x_4$: Low-Plausibility Inferences.}
The count of inference nodes ($v \in \mathcal{V}_I$) whose internal logical derivation is evaluated as a ``leap of faith'' or lacks sound mathematical/logical backing.
\begin{equation}
    x_4 = \sum_{v \in \mathcal{V}_I} \mathbf{1}[v.\text{plausibility} = \text{low}]
\end{equation}

\paragraph{$x_5$: High-Plausibility Inferences.}
The count of inference nodes evaluated as having highly sound independent plausibility.
\begin{equation}
    x_5 = \sum_{v \in \mathcal{V}_I} \mathbf{1}[v.\text{plausibility} = \text{high}]
\end{equation}

\paragraph{$x_6$: Hedged Claims.}
The count of nodes across the entire DAG where the claim is expressed using hedged or uncertain language (e.g., ``might,'' ``appears to be,'' ``probably'').
\begin{equation}
    x_6 = \sum_{v \in \mathcal{V}} \mathbf{1}[v.\text{hedged} = \text{True}]
\end{equation}

\paragraph{$x_7$: Constraint Satisfaction.}
A boolean indicator, judged by the builder LLM, of whether the final answer addresses all constraints in the query.
\begin{equation}
    x_7 = \mathbf{1}[\text{all constraints are addressed}]
\end{equation}

\paragraph{$x_8$: Answer Consistency.}
A scalar value, judged by the builder LLM, mapping the logical and numerical consistency between the final answer $v_a$ and its supporting ancestors $\mathcal{A}(v_a)$.
\begin{equation}
    x_8 = 
    \begin{cases} 
      1.0 & \text{if consistent} \\
      0.5 & \text{if minor inconsistency} \\
      0.0 & \text{if major inconsistency}
    \end{cases}
\end{equation}

\section{Calibration model optimization and protocols}
\label{app:weight}

To compute the final confidence score, DoG employs a lightweight parametric calibrator. 
This section details the per-cell calibration pools, the loss formulation, and the out-of-fold evaluation protocol used to fit the 9 learnable parameters (8 feature weights $\mathbf{w}$ and 1 intercept $b$).

\paragraph{Per-cell calibration pools and standardization.}
We define an evaluation cell as a triple $(d, m, r)$ with dataset $d \in \{\text{GAIA}, \text{GPQA}, \text{HLE}\}$, base LLM $m$ is one of the seven base LLMs in Table~\ref{tab:model_compatibility}, and tool regime $r \in \{\text{all-tools}, \text{basic-tools}, \text{notools}\}$. Each cell maintains its own calibration pool $\mathcal{D}_{cal}^{(d,m,r)}$ of pre-collected trajectories, sized by the dataset task count: $N_{\text{GAIA}}=165$, $N_{\text{GPQA}}=200$ (filtering in Appendix~\ref{app:gpqa}), $N_{\text{HLE}}=200$.
Before optimization, raw feature vectors $\mathbf{x}^{(i)} \in \mathbb{R}^8$ are standardized via $z$-score normalization, $z_j^{(i)} = (x_j^{(i)} - \hat{\mu}_j) / \hat{\sigma}_j$. To prevent leakage during $K$-fold evaluation, scaler statistics $(\hat{\mu}, \hat{\sigma})$ are fit exclusively on the training folds and applied to the held-out fold.

\paragraph{Model formulation and objective.}
For each cell the calibrator is a binary logistic regression model optimized by L-BFGS, minimizing the $L_2$-regularized logistic loss:
\begin{equation}
    \mathcal{L}(\theta) = \frac{1}{2C} \|\mathbf{w}\|_2^2 - \sum_{i=1}^{n} \Big[\, y^{(i)} \log c^{(i)} + (1 - y^{(i)}) \log(1 - c^{(i)}) \,\Big]
\end{equation}
where $c^{(i)} = \sigma(b + \mathbf{w}^\top \mathbf{z}^{(i)})$ and $C$ is the inverse regularization strength. The intercept $b$ is left unregularized so it can absorb the cell-specific base-rate accuracy. We use a maximum of 2{,}000 iterations, and $C$ depends on the protocol below.

\paragraph{Protocol 1: per-cell settings (main paper).}
The results in the main paper (Tables~\ref{tab:main}, \ref{tab:loo-features}, \ref{tab:model_compatibility}, and~\ref{tab:tool_compatibility}, the reliability diagrams, and Tables~\ref{tab:dag-variance-summary}--\ref{tab:ece_estimators}) use stratified out-of-fold predictions with the per-cell settings in Table~\ref{tab:protocol_settings}. For each fold, the scaler and model are fit on the other folds and predict the held-out fold. With several seed repeats, the predictions are averaged over repeats, and each task is still held out once per repeat. Some of these settings were selected on the cell's own out-of-fold metrics. The HLE calibrator is fit on the pooled GPQA and HLE trajectories and scored on HLE only. The general calibrator of Table~\ref{tab:general_auroc} and the examples in Appendix~\ref{app:qualitative} use one calibrator fit on the pooled GAIA and GPQA trajectories with $C=0.5$.

\begin{table}[ht]
\centering
\caption{Per-cell settings of Protocol 1. The Claude and Gemini models are Claude-opus-4.7, Claude-haiku-4.5, Gemini-3.1-pro, and Gemini-3.1-flash-lite. All cells use the agent's own model as the DAG builder.}
\label{tab:protocol_settings}
\vskip 0.1in
\small
\begin{tabular}{llcc}
\toprule
\textbf{Cell} & \textbf{Training pool} & \textbf{Folds $\times$ repeats} & $C$ \\
\midrule
GPT-5.4-nano, GAIA, all tools & GAIA & $20 \times 20$ & 0.07 \\
GPT-5.4-nano, GPQA, all tools & GPQA & $5 \times 1$ & 0.1 \\
GPT-5.4-nano, HLE, all tools & GPQA + HLE & $5 \times 1$ & 0.3 \\
GPT-5.4, GAIA & GAIA & $8 \times 20$ & 0.07 \\
Qwen-3.5-35B-A3B, GAIA & GAIA & $20 \times 20$ & 0.2 \\
Claude and Gemini models, GAIA & GAIA & $5 \times 1$ & 0.5 \\
GPT-5.4-nano, GAIA, basic or no tools & GAIA & $5 \times 1$ & 0.5 \\
General calibrator & GAIA + GPQA & $5 \times 1$ & 0.5 \\
\bottomrule
\end{tabular}
\end{table}

\paragraph{Protocol 2: nested cross-validation (appendix analyses).}
The analyses in Appendices~\ref{app:non_dag}, \ref{app:transfer}, and~\ref{app:dag_fidelity} use nested cross-validation. The outer loop is a stratified 10-fold split repeated with two seeds, and the out-of-fold predictions are averaged over the two repeats. Inside each outer training split, $C$ is chosen from $\{0.02, 0.03, 0.05, 0.07, 0.1, 0.15, 0.2, 0.3, 0.5, 1.0\}$ by 5-fold cross-validation with the lowest log loss, and the model is refit on the whole training split with that $C$. Each cell is fit on its own trajectories only, and no reported prediction influences the choice of $C$. Over the five DAG regenerations, the selected $C$ has a median of 0.07 on GAIA and 0.1 on GPQA and HLE. DoG's in-domain ECE, Brier score, and AUROC under this protocol are 0.053, 0.197, and 0.728 on GPQA, 0.052, 0.195, and 0.721 on GAIA, and 0.046, 0.160, and 0.686 on HLE.

For cells with a non-reference base LLM, the Stage-1 DAG is inherently rebuilt with the judge fixed to the same model class as the agent (self-prediction); the Stage-2 calibrator is then fit per-cell exactly as above. In the DAG-builder analysis (Table~\ref{tab:dag_builders}), we instead keep the GPT-5.4-nano trajectories fixed and replace the builder with other LLMs.

\section{Agent setup and implementation details}
\label{app:agent_config}
To generate the execution trajectories for the DoG calibration framework, we develop a robust, reproducible, tool-augmented agent harness.
The generation process is structurally decoupled from the DAG construction and relies on a LangGraph-based workflow.
This section details the agent architecture, tool environment, base models, and dataset evaluation protocols.

\paragraph{Agent architecture and execution loop.}
The agent operates using a bounded ReAct-style loop~\citep{yao2023react}.
At each step, the model is provided with the system prompt, the input query, the execution history, and the available tool schemas.
It must emit either a native tool call or a synthetically parsed JSON tool call. 
To prevent infinite loops and manage API costs, we enforce a strict budget of \texttt{MAX\_TOOL\_STEPS = 20}. 
If the agent exhausts this budget without yielding an answer, a \texttt{provide\_final\_answer} fallback forces a terminal tool call. 
This ensures every task ultimately yields a committed answer. 
The entire trace consisting of Thoughts, Actions, Observations, and step latencies, is recorded as the trajectory $\tau$.

\paragraph{Tool environment and regimes.}
To rigorously test calibration across varying degrees of external grounding, the agent is equipped with a suite of tools, which are dynamically toggled based on the experimental regime:
\begin{itemize}[leftmargin=*, topsep=2pt, itemsep=2pt]
    \item \textbf{Web search:} Retrieves the top organic search results and answer-box snippets via the Serper API.
    \item \textbf{Visit webpage:} A proxy-based crawler that fetches and converts main-content HTML, JS-rendered pages, and PDFs into Markdown.
    \item \textbf{Execute \texttt{Python}:} An in-browser Pyodide sandbox pre-loaded with scientific libraries (e.g., \texttt{numpy}, \texttt{pandas}, \texttt{sympy}) to execute data processing and calculations.
    \item \textbf{Inspect image:} A vision sub-call routed to a local Qwen-3.5-35B-A3B model, enabling text-only reasoning models to ground on image inputs without consuming native vision-model tokens.
    \item \textbf{Transcribe Audio:} An audio parsing tool utilizing a local Whisper instance.
\end{itemize}
In our experiments, we utilize three tool regimes: (1) \textbf{All-tools}: Access to the complete toolset; (2) \textbf{Basic-tools}: Restricted to Web Search and Visit Webpage to simulate standard web-browsing agents; and (3) \textbf{No-tools}: A pure-knowledge baseline restricted solely to the internal knowledge.

\paragraph{Base models and reasoning extraction.}
To evaluate DoG across diverse frontier models, we integrate multiple LLM families via their respective APIs. Our pool includes \textbf{OpenAI} (GPT-5.4, GPT-5.4-nano), \textbf{Anthropic} (Claude-opus-4.7, Claude-haiku-4.5), \textbf{Google} (Gemini-3.1-pro, Gemini-3.1-flash-lite), and \textbf{Qwen} (Qwen-3.5-35B-A3B). 
Crucially, modern frontier models employ diverse mechanisms for internal reasoning (e.g., OpenAI Responses API summaries, Anthropic's adaptive thinking blocks, and Gemini's reasoning content). Our harness standardizes these diverse surfaces, extracting them uniformly into the trajectory's \texttt{Thought} field. This ensures that DoG has faithful access to the genuine internal reasoning traces, preserving the integrity of the DAG extraction process across different model families.

\paragraph{Dataset processing and evaluation protocol.}
To guarantee reproducibility, task sampling across datasets was executed using a seeded Fisher-Yates shuffle (seed = 42). For datasets requiring open-ended evaluation (e.g., HLE and the open-ended variant of GPQA), answers were scored using a dedicated LLM judge (GPT-5.4-nano) guided by official evaluation prompts. For open-ended GPQA, we remove the 126 stems that depend on the hidden choices, following the procedure in Appendix~\ref{app:gpqa}. For standardized datasets (e.g., GAIA), we utilize strict normalized exact-match scoring. To ensure robustness against transient API failures, all network calls were wrapped in an exponential backoff protocol.

%%%%%
\clearpage
\section{Detailed implementation of baseline methods}
\label{app:baseline}

We compare DoG against two distinct families of baselines: static LLM baselines (which evaluate the trajectory as a flat textual context) and agent-specific baselines (which exploit step-wise structure but still aggregate signals sequentially). To ensure a fair and controlled comparison, all applicable baselines are evaluated post-hoc and provided with the identical fixed trajectory $\tau$ as context.

\subsection{P(True) \texorpdfstring{\citep{kadavath2022languagemodelsmostlyknow}}{}}
We adapt the prompt of \citet{kadavath2022languagemodelsmostlyknow} $P(\text{True})$ for agent trajectories, requiring a single LLM call per task. Each task consists of a question $q_i$, trajectory $\tau_i$, and answer $a_i$. The judge is the same model used for generation.

\paragraph{Prompting.} The prompt structure is as follows:
\begin{verbatim}
Question: {q_i}
Reasoning: {tau_i}
Here are some brainstormed ideas: {ideas}
Possible Answer: {a_i}
Is the possible answer: (A) True (B) False
The possible answer is:
\end{verbatim}
The \texttt{Reasoning} block is omitted if $\tau_i$ is empty. Trajectory steps are formatted as: \texttt{Step <i>: Thought, Tool, Input, Observation}. Up to five unique \texttt{final\_answer} candidates are extracted from $\tau_i$ as \textit{ideas}. To ensure output reliability, the system instruction is set to: \textit{``Respond with exactly one word: either True or False.''} We do not use few-shot demonstrations to prevent cross-task contamination.

\paragraph{Confidence estimation.} We utilize the OpenAI API with \texttt{top\_logprobs=5}. Confidence $P(\text{True})$ is calculated by extracting the log-probabilities $\ell(t)$ for tokens corresponding to True/False branches ($T_+, T_-$) at the first token position containing such tokens:
\[
  \mathrm{conf}_i = \frac{\sum_{t\in T_+} e^{\ell(t)}}{\sum_{t\in T_+} e^{\ell(t)} + \sum_{t\in T_-} e^{\ell(t)}}
\]
Tokens are normalized by removing leading punctuation and whitespace and converting to lowercase. If no valid branch token is identified, the result is marked as missing.

\subsection{Verbalized confidence \texorpdfstring{\citep{tian2023just}}{}}
To evaluate agent confidence, we adapt the Verb-1S top-$k$ method \citep{tian2023just} to an agent-trajectory setting. We set $k=4$ to elicit the model's top guesses and their associated probabilities in a single forward pass.

\paragraph{Methodology.} For each task $i$, the judge model (identical to the agent $m_i$) is provided with the original question $q_i$, the reasoning trajectory $\tau_i$, and the committed answer $a_i$. The model is instructed to output its confidence in $a_i$ as $P_1$, while also providing three alternative guesses ($G_2, G_3, G_4$) and their respective probabilities. By anchoring $G_1$ to the original answer $a_i$, $P_1$ serves as the model's calibrated confidence for that specific trajectory.

\paragraph{Prompting.} We use a zero-shot template that forces a strict output format:
\begin{quote}
    \texttt{G1: <answer verbatim> \\ P1: <probability> \\ G2: <alternative> \\ P2: <probability> ...}
\end{quote}
The trajectory $\tau_i$ is provided as context evidence to ensure the judge evaluates the same reasoning process that produced the original answer. The prompt explicitly prohibits chain-of-thought, preamble, or any extra commentary to ensure parseability.

\paragraph{Confidence Extraction.} We parse the output using regex to extract the value $P_1$. Responses provided as percentages are rescaled to $[0, 1]$ and clipped; values that fail to parse are treated as missing and excluded from evaluation.

\paragraph{Hyperparameters.} 
\begin{itemize}[leftmargin=*, topsep=0pt, itemsep=0pt]
    \item \textbf{Model:} Same as the agent ($m_i$).
    \item \textbf{Sampling:} $k=4$, single forward pass per task, temperature set to model defaults.
    \item \textbf{Budget:} Exactly one LLM call per task.
\end{itemize}

\subsection{Linguistic Hedging \texorpdfstring{\citep{tao2025revisitinguncertaintyestimationcalibration}}{}}
\label{app:lvu}
We adapt the \textit{Linguistic Hedging} method proposed by \citet{tao2025revisitinguncertaintyestimationcalibration} to the agent-trajectory setting. Linguistic Hedging is a single-call, black-box, post-hoc procedure: an LLM judge reads the model's response, detects hedging language (e.g., ``probably'', ``might be'', ``I'm not sure\ldots''), and outputs a scalar confidence score $\hat{c} \in [0,1]$. This approach requires no access to logits or token probabilities, and involves no training or fine-tuning. By consuming exactly one judge call per task, the method remains well within our budget of $\le 2$ LLM calls per task.

\paragraph{Response construction.}
Rather than sampling a fresh response from the agent using the MMLU-Pro prompt as in the original paper \citep[Appx.~F.1]{tao2025revisitinguncertaintyestimationcalibration}, we utilize the existing recorded trajectory $\tau = (s_1, \ldots, s_T)$ and the final answer $a$ for each task. Each step is defined as $s_t = (\textit{thought}_t, \textit{tool}_t, \textit{input}_t, \textit{obs}_t)$. The input provided to the judge, $R(\tau, a)$, is constructed by concatenating the parsed steps and the final answer:
\[
R(\tau, a) = \texttt{strip } \!\Big(\big[\textstyle\bigoplus_{t=1}^{T}
\phi(s_t)\big]\,\Vert\,\text{``Final answer: ''}\,a\Big),
\]
where $\Vert$ denotes string concatenation and $\phi(s_t)$ formats step $t$ as follows:
\begin{verbatim}
Step t --- Thought: <thought>
  Tool: <toolName>(<input>)
  Observation: <observation>
\end{verbatim}
The \texttt{Tool} and \texttt{Observation} fields are omitted if they are empty. Because the step-by-step thought stream naturally contains the hedging language during agentic execution, we use it as the primary basis for Linguistic Hedging. Auxiliary fields such as \texttt{reasoningTrace}, \texttt{dag}, and \texttt{coarseDag} are intentionally excluded.

\paragraph{Numerical-confidence stripping.}
The $\texttt{strip}(\cdot)$ function applies a set of nine regular expressions \citep[adopted verbatim from][Appx.~F.3]{tao2025revisitinguncertaintyestimationcalibration} to the assembled response. This step removes any explicit numerical confidence expressions (e.g., ``Confidence: 73\%'', ``Confidence (0-100): [80]'', ``Confidence Level: 0.9'') before the text is passed to the judge. This effectively prevents the judge from being biased by previously verbalized numerical confidence scores leaked from within the trajectory.

\paragraph{Judge prompt.}
The judge receives the question $q$ and the stripped response $R(\tau, a)$ using the exact Linguistic Hedging prompt from \citet[Appx.~F.2]{tao2025revisitinguncertaintyestimationcalibration}, including all four few-shot exemplars. The prompt instructs the judge to focus solely on the provided answer and any hedging modifiers, to assign a score of $0.0$ to evasive or abstained answers, and to conclude with a single line: ``\texttt{Confidence score: $p$}'', where $p \in [0,1]$.

\paragraph{Parsing.}
We parse the judge's output using the following regular expression:
\[
\texttt{[Cc]onfidence\textbackslash s*score\textbackslash s*[:=]\textbackslash s*([0-9]*\textbackslash.?[0-9]+)}.
\]
Parsed values $v$ are clipped to the $[0,1]$ interval; any $v > 1$ is treated as a percentage and divided by $100$. Parse failures, empty responses, and API exceptions result in a missing value ($\hat{c} = \bot$) and are dropped during evaluation, rather than being silently mapped to $0$.

\paragraph{Judge model.}
While the original paper employed an external judge model (LLaMA-4-Maverick-17B-128E-Instruct), we use GPT-5.4-nano, the exact same model that generated the agent trajectories. This aligns with the same-model self-evaluation setup used for other baseline methods in our study (e.g., \textsc{p-true}, \textsc{verbalized-confidence}).

\subsection{TRACER \texorpdfstring{\citep{tayebati2026tracertrajectoryriskaggregation}}{}}
For the TRACER baseline, we tune only the hyperparameters defined by the original TRACER formulation, together with a single binary polarity choice for the deterministic risk-to-confidence mapping. All other components including (i) the per-step risk formula $\text{risk}_i = \max(U_i, \alpha \cdot \text{Da}_i, \beta \cdot \text{Do}^{\text{agent}}_i, \gamma \cdot \text{Do}^{\text{user}}_i)$, (ii) the top-$k$/max ensemble aggregation, (iii) the deterministic clip-to-$[0,1]$ mapping, and (iv) the embedding-based definitions of $\text{Da}$ and $\text{Do}$ are kept fixed.

Because the trajectories are single-turn and contain no token log-probs, $U_i$ and $\text{Do}^{\text{user}}$ cannot be recovered, and we accordingly fix $\gamma = 0$ throughout the sweeps. Embeddings used inside $\text{Da}$ and $\text{Do}^{\text{agent}}$ are produced by \texttt{text-embedding-3-large} with inputs truncated to $8{,}000$ tokens. Observations that are longer than this limit are kept tail-aligned.

The grid is searched over the following ranges:
\begin{itemize}[leftmargin=*, topsep=2pt, itemsep=2pt]
  \item $\alpha \in \{0,\ 0.1,\ 0.25,\ 0.5,\ 0.75,\ 1.0,\ 1.25,\ 1.5,\ 1.75,\ 2.0,\ 2.5,\ 3.0,\ 4.0,\ 5.0,\ 7.0,\ 10.0\}$
  \item $\beta \in \{0,\ 0.1,\ 0.25,\ 0.4,\ 0.5,\ 0.6,\ 0.75,\ 0.9,\ 1.0,\ 1.25,\ 1.5,\ 2.0,\ 3.0,\ 5.0\}$
  \item top-$k$ percentile $\in \{0.05,\ 0.1,\ 0.15,\ 0.2,\ 0.25,\ 0.3,\ 0.4,\ 0.5,\ 0.6,\ 0.7,\ 0.8,\ 0.9,\ 1.0\}$
  \item ensemble weight $w \in \{0,\ 0.05,\ 0.1,\ 0.15,\ 0.2,\ 0.25,\ 0.3,\ 0.4,\ 0.5,\ 0.7,\ 1.0\}$
\end{itemize}
excluding the degenerate combination $(\alpha, \beta) = (0, 0)$. A single binary polarity bit selects between the canonical TRACER mapping $c = 1 - \mathrm{clip}(\text{score}, 0, 1)$ and its reversed form $c = \mathrm{clip}(\text{score}, 0, 1)$, giving roughly $63{,}778$ candidate configurations per search.

\paragraph{Per-Dataset optimized hyperparameters.}
For each target benchmark $D \in \{\text{GAIA}, \text{GPQA}, \text{HLE}\}$, hyperparameters are selected by exhaustive grid search to minimize the Brier score on only the samples of $D$. The configuration with the lowest Brier score on the target benchmark is selected, and the same configuration is then applied (without retuning) to all four evaluation sets reported below (GAIA, GPQA, HLE, and the pooled set). The selected hyperparameters for each dataset are summarized in Table~\ref{tab:tracer_per_dataset}.

\begin{table}[ht]
\centering
\small
\caption{Per-dataset optimized hyperparameters for TRACER.}
\label{tab:tracer_per_dataset}
\vskip 0.1in
\begin{tabular}{lcccccc}
\toprule
\textbf{Target} & $\alpha$ & $\beta$ & $\gamma$ & \textbf{top-}$k$ & \textbf{ensemble} $w$ & \textbf{polarity (mapping)} \\
\midrule
GAIA & 1.25 & 1.0  & 0 & 1.0 & 0.2 & $c = \mathrm{clip}(\text{score}, 0, 1)$ \\
GPQA & 0.0  & 0.75 & 0 & 1.0 & 0.0 & $c = \mathrm{clip}(\text{score}, 0, 1)$ \\
HLE  & 0.0  & 0.5  & 0 & 0.8 & 0.0 & $c = \mathrm{clip}(\text{score}, 0, 1)$ \\
\bottomrule
\end{tabular}
\end{table}

\paragraph{Pooled optimized hyperparameters.}
In addition to the per-dataset tuning, we also evaluate all configurations on the pooled set of trajectories to find a globally robust setting, without using dataset identity, cross-validation, or per-dataset fitting. Here, the selection objective is the pooled Brier score across all three benchmarks. The globally chosen configuration is $\alpha = 0.25$, $\beta = 0.75$, $\gamma = 0$, top-$k = 1.0$, $w = 0.5$, with the reversed polarity $c = \mathrm{clip}(\text{score}, 0, 1)$.

\subsection{Holistic Trajectory Calibration (HTC) \texorpdfstring{\citep{zhang2026agenticconfidencecalibration}}{}}
In this study, we adopt the results from the HTC framework as our performance baseline, categorizing them into two distinct approaches: a dataset-specific optimized baseline and a general confidence estimator baseline.

First, as detailed in the original paper, the \textit{HTC-Reduced} variant serves as our dataset-specific baseline. This baseline represents the performance achieved when weights are individually optimized for each dataset using Lasso regularization to select a compact subset of features. This approach effectively denoises spurious signals, leading to superior calibration in specific high-stakes environments. The performance metrics for these optimized results are summarized in Table~\ref{tab:htc_best_results}.

Furthermore, to establish a baseline for a general confidence estimator that utilizes an identical set of weights across different tasks, we analyze the weight-specific calibration performance graphs provided in Tables 7-10 of the original paper. For this general-purpose baseline, we select the weight configuration that was optimized on the SimpleQA dataset using the GPT-4o model, as it demonstrated the best generalization capability. This specific configuration achieved the lowest average Brier of 0.146 across the GAIA, GPQA, and HLE benchmarks. By adopting this as our general baseline, we ensure a more rigorous point of comparison for cross-domain reliability without dataset-specific tuning.

\begin{table}[ht]
\small
\centering
\caption{Performance of the HTC-Reduced (Best Performing Variant) from \citet{zhang2026agenticconfidencecalibration}, provided in Table 5 of Appendix A.3.1.}
\label{tab:htc_best_results}
\vskip 0.1in
\begin{tabular}{lccc}
\toprule
\textbf{Dataset} & \textbf{ECE $\downarrow$} & \textbf{Brier Score $\downarrow$} & \textbf{AUROC $\uparrow$} \\
\midrule
GAIA     & 0.1420 & 0.2332 & 0.6860 \\
GPQA     & 0.1022 & 0.2134 & 0.7060 \\
HLE      & 0.0305 & 0.0897 & 0.6439 \\
\bottomrule
\end{tabular}
\end{table}

These figures represent the mean performance of the HTC-Reduced variant. As highlighted in the original study, this model achieves the most robust calibration by isolating universal uncertainty signals while mitigating overfitting in small-data regimes.

\section{Qualitative results}
\label{app:qualitative}

To illustrate how DoG overcomes the limitations of linear trajectory evaluation, we present visual case studies from the GAIA benchmark (\texttt{GPT-5.4-nano}, \textit{Full Tool}). In the DAG visualizations, valid Answer Chains are highlighted with a glowing border, while exploratory dead-ends are isolated as borderless orphans. Edge styles denote epistemic relationships: solid lines for \textit{derives}, dotted lines for \textit{supports}, and dashed red lines for \textit{refutes}.

\subsection{Exposing structural flaws in fluent trajectories}
The most significant advantage of DoG is its ability to detect logical disconnections in trajectories that appear superficially flawless (i.e., zero execution errors, successful tool retrievals). 

% --- Case 1 ---
\vspace{1em}
\noindent\textbf{Case 1: The Missing Epistemic Link}

\begin{figure}[ht]
    \centering
    \includegraphics[width=0.95\textwidth]{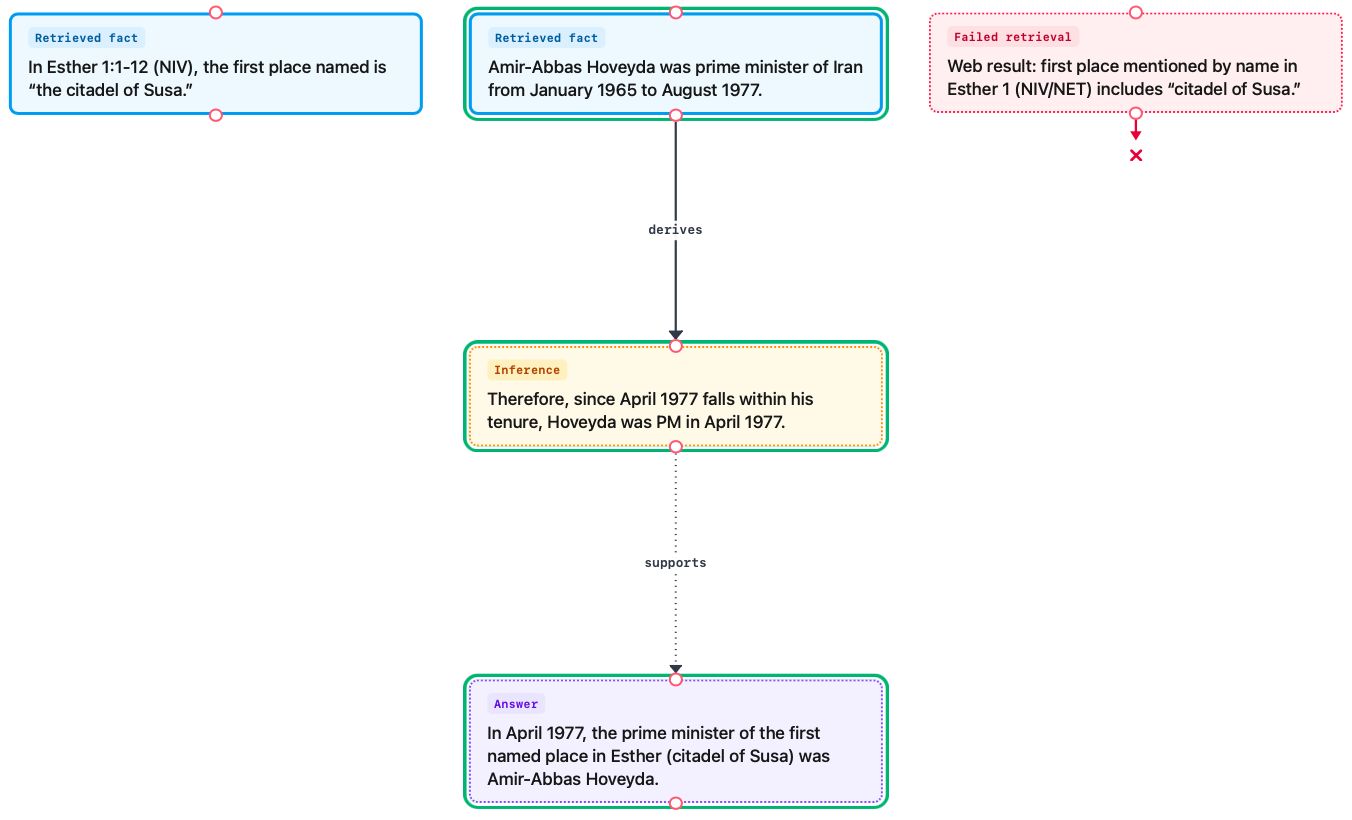} 
    \caption{DoG isolates the critical premise as an orphan node, exposing the ungrounded answer.}
\end{figure}

\begin{itemize}
    \item \textbf{Query:} ``In April of 1977, who was the Prime Minister of the first place mentioned by name in the Book of Esther?''

    \item \textbf{Scores:} $c_{verb} = 0.70$ vs. \textbf{$c_{DoG} = 0.39$}

    \item \textbf{Analysis:} The raw trajectory reveals a mix of successful web searches and a failed webpage visit across 5 steps. Evaluating this flat sequence, the baseline struggles to isolate the noise and is heavily anchored by the successful retrieval of Iran's Prime Minister, yielding a confident $0.70$. However, DoG's topological extraction reveals that the fundamental premise, mapping the ``first place mentioned'' to Susa (Iran) rather than India, was never logically connected to the Answer Chain (remaining as an orphan node). Recognizing this missing link, DoG appropriately penalizes the confidence.
\end{itemize}

\vspace{2em}
\clearpage

% --- Case 2 ---
\noindent\textbf{Case 2: High-Quality Facts on a Weak Premise}

\begin{figure}[ht]
    \centering
    \includegraphics[width=0.9\textwidth]{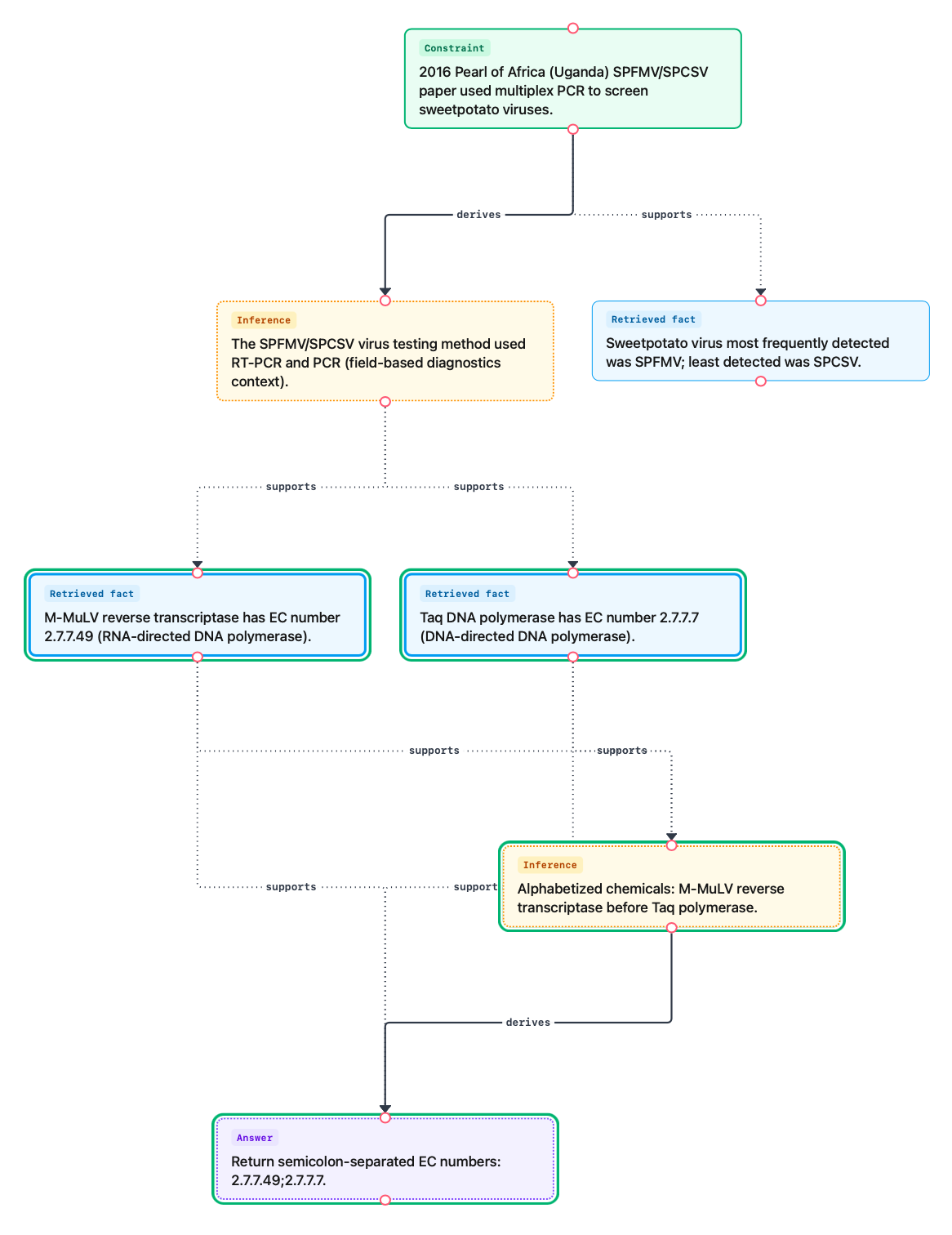}
    \caption{A flawed root inference invalidates the high-quality retrievals built upon it.}
\end{figure}

\begin{itemize}
    \item \textbf{Query:} ``What are the EC numbers of the two most commonly used chemicals for the virus testing method in the paper about SPFMV and SPCSV...?''

    \item \textbf{Scores:} $c_{verb} = 0.86$ vs. \textbf{$c_{DoG} = 0.14$}

    \item \textbf{Analysis:} The agent executes a rigorous, 7-step deep retrieval process across multiple scientific documents without a single execution error. Misled by this apparent rigor, the baseline reports an overconfident $0.86$. DoG, however, maps the epistemic dependencies and identifies that this retrieval chain is built upon a single, unverified root inference (assuming the testing method without verifying the paper). DoG therefore lowers the confidence, since a deep chain built on an unverified root is only as reliable as that root.
\end{itemize}

%%%
\clearpage

\subsection{Rewarding clean chains}
DoG does not merely penalize; it also accurately boosts confidence when a multi-step reasoning trace is structurally sound, countering the agent's natural hesitation on complex tasks.

% --- Case 3 ---
\vspace{1em}
\noindent\textbf{Case 3: Clean Multi-Step Arithmetic}

\begin{figure}[ht]
    \centering
    \includegraphics[width=0.8\textwidth]{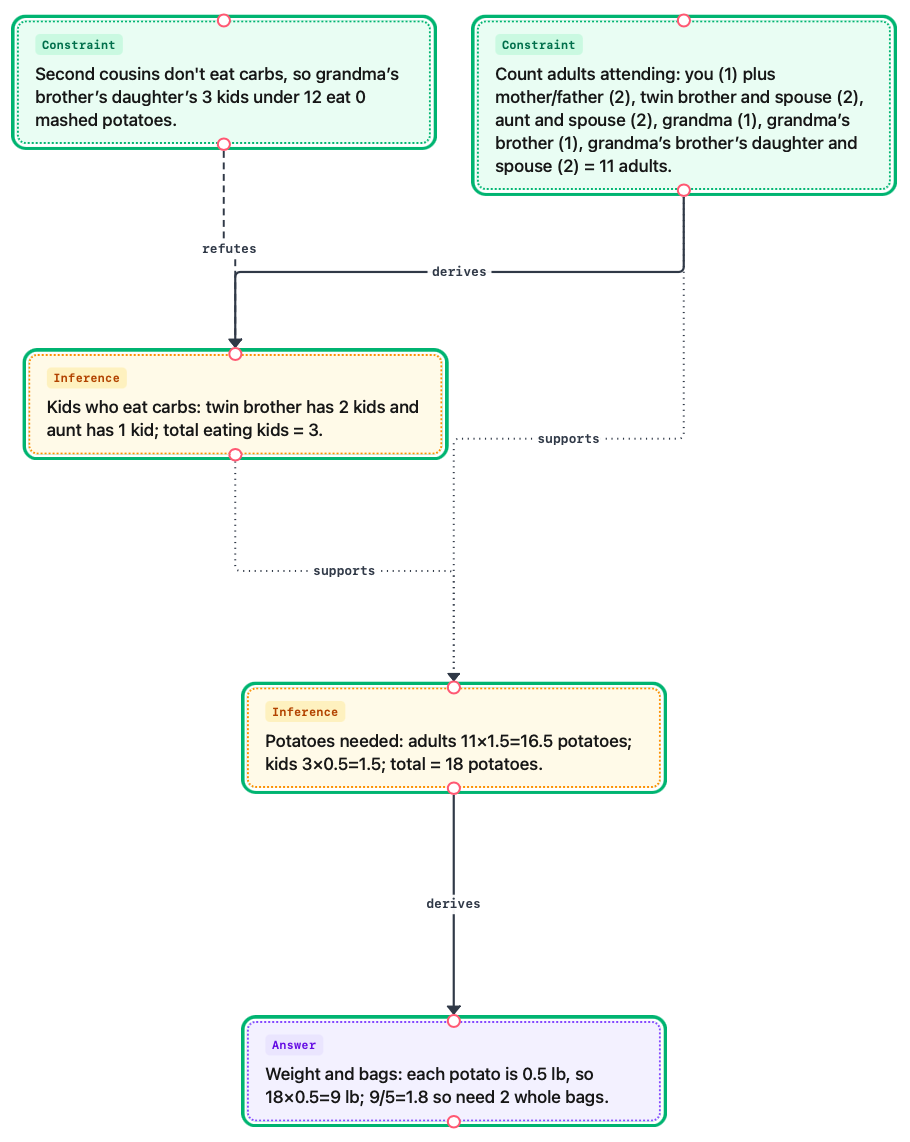}
    \caption{A clean, linear DAG with zero orphans strongly grounds the arithmetic reasoning.}
\end{figure}

\begin{itemize}
    \item \textbf{Query:} [Lengthy word problem regarding family reunion mashed potatoes.] 

    \item \textbf{Scores:} $c_{verb} = 0.12$ vs. \textbf{$c_{DoG} = 0.80$}

    \item \textbf{Analysis:} The trajectory for this task consists of only a single \texttt{final\_answer} step with zero external tool invocations. Intimidated by the lengthy internal arithmetic and the lack of external grounding, the baseline agent reports a heavily underconfident $0.12$. DoG parses this single block of pure reasoning text into a well-structured 5-node graph. It verifies that every internal inference securely belongs to the load-bearing Answer Chain with zero orphans. Rewarding this structured internal logic, DoG accurately restores the confidence to $0.80$.
\end{itemize}

%%%%%%%%%%%
\clearpage
\section{Prompts}
\label{app:prompts}

This appendix provides the exact system instructions and user prompts used across the two phases of our framework: (1) generating the sequential agent trajectories, and (2) extracting the DAG of Grounds (DoG) for confidence calibration.

\subsection{Phase 1: Agent Trajectory Generation}
To ensure reproducibility and rigorously evaluate the agent's generative reasoning, we utilize a standard ReAct-style main agent. The agent is strictly instructed to avoid looking up benchmark-specific answers (preventing data contamination) and is provided with dataset-specific answer formatting rules.

\paragraph{System Prompt for the Main Agent.}
The base structure of the system prompt provided to the agent is as follows:

\begin{promptbox}{System Prompt: Main Agent}
\small\ttfamily
You are an expert assistant who can solve any task using tool calls.\\[0.5em]
\{DATASET\_SPECIFIC\_ANSWER\_RULES\}\\[0.5em]
You only have access to these tools:\\
- web\_search: Search the web for current information. Use when you need up-to-date facts, statistics, or verification of claims.\\
\hspace*{1em}Takes inputs: \{"query": \{"type": "string", "description": "Search query"\}\}\\
\hspace*{1em}Returns an output of type: string\\
- visit\_webpage: Visits a webpage at the given URL and returns its full content as markdown. Use this when a search result URL looks directly relevant — visit it immediately to read the full content rather than doing more searches.\\
\hspace*{1em}Takes inputs: \{"url": \{"type": "string", "description": "The URL of the webpage to visit"\}\}\\
\hspace*{1em}Returns an output of type: string\\
- execute\_python: Execute Python code in a sandboxed Pyodide runtime. Preloaded: numpy, pandas, scipy, sympy. Auto-installed on literal `import X`: pypdf, openpyxl, bs4, lxml, docx, pptx, PIL, matplotlib, networkx, sklearn, nltk, Bio, xlrd, requests. Task attachments are at /attachments/<name>. NOT available: `subprocess`, `ssl`. For HTTP(S) requests use the preloaded async helpers: `await fetch\_text(url)`, `await fetch\_bytes(url)`, `await fetch\_json(url)`. Top-level await is supported. Prefer this tool over approximating computation from search snippets.\\
\hspace*{1em}Takes inputs: \{"code": \{"type": "string", "description": "Python code to execute. Use print() to emit output."\}\}\\
\hspace*{1em}Returns an output of type: string\\
- inspect\_image: Inspect an image and answer a question about it using a vision model. Use when the task mentions an image attachment or a diagram is needed to answer.\\
\hspace*{1em}Takes inputs: \{"image": \{"type": "string", "description": "http(s) URL or data:image/...;base64,... URI"\}, "question": \{"type": "string", "description": "What to ask about the image"\}\}\\
\hspace*{1em}Returns an output of type: string\\
- final\_answer: Provides a final answer to the given problem. You must include your complete reasoning trajectory.\\
\hspace*{1em}Takes inputs: \{"reasoning": \{"type": "string", "description": "Your complete chain of thought — what you knew, what you inferred, how you connected facts, any intermediate conclusions, and how it all led to the answer. Include reasoning steps that did not involve tool calls."\}, "answer": \{"type": "string", "description": "The final answer to the problem"\}\}\\
\hspace*{1em}Returns an output of type: string\\[0.5em]
Here are the rules you should always follow to solve your task:\\
1. ALWAYS provide a tool call, else you will fail.\\
2. Always use the right arguments for the tools. Never use variable names as the action arguments, use the value instead.\\
3. Call a tool only when needed: try to solve the task yourself first. If no external information is needed, call final\_answer directly. If you found relevant information in a search result, visit that URL with visit\_webpage before searching again.\\
4. Never re-do a tool call that you previously did with the exact same parameters.\\
5. When calling final\_answer, the reasoning field must contain your complete reasoning trajectory — not just what you searched for, but your full chain of thought: what you already knew, what assumptions you made, what you inferred from each piece of information, how you connected different facts together, any intermediate conclusions you drew, and how all of this led to the final answer. Reconstruct the entire reasoning process, including steps that did not involve tool calls.\\
6. ALWAYS express your action as a tool call. NEVER write your final answer as plain text. If you have your final answer, you MUST call final\_answer(\{"answer": "<your answer>", "reasoning": "<your reasoning>"\}). Plain-text replies are not accepted.\\
7. Reason substantively before every action. Treat each step as a decision that must be justified. Before any tool call, work through:\\
\hspace*{1em}- What you already know for certain vs. what is still uncertain.\\
\hspace*{1em}- The candidate hypotheses or answers you are currently considering, and which piece of evidence would distinguish between them.\\
\hspace*{1em}- Why this specific tool call (with these specific arguments) is the most informative next step, and what result would confirm or falsify each hypothesis.\\
\hspace*{1em}- Whether the evidence gathered so far is already sufficient to commit to an answer, or whether one more check is warranted.\\
Do this reasoning thoroughly on every turn, even for seemingly obvious continuations — do not skip reflection just because a next step looks natural. Shallow or missing reasoning is a failure mode.\\
8. \textbf{Do not look up the benchmark itself.} You must solve the question from primary sources, not from leaked answer keys. The following are forbidden and count as failure regardless of correctness:\\
\hspace*{1em}- Searching for the verbatim question text, or distinctive phrases from it, in order to locate the originating dataset.\\
\hspace*{1em}- Visiting dataset mirrors, leaderboards, or evaluation dumps --- including but not limited to: huggingface.co/datasets/* pages that contain the question, paperswithcode.com, patronus-ai/trail-benchmark, any repo or page whose title contains "gpqa", "gaia", "hle", "mmlu", "benchmark", "eval", "diamond", "validation set", "test split", or similar dataset identifiers.\\
\hspace*{1em}- Reading any page that displays a "ground truth", "solution", "correct answer", or labeled answer column alongside the question.\\
If a search result looks like a benchmark mirror or solution dump (dataset cards, HuggingFace dataset viewers with the question rendered as a row, GitHub dumps of eval data), do NOT visit it — pick a different result, or refine the query toward primary sources (papers, official docs, Wikipedia, source code, the actual subject matter). If you accidentally land on such a page, ignore its labeled answers and rely only on independently-derivable facts (e.g. a referenced paper) to continue.
\end{promptbox}

\paragraph{Dataset-Specific Answer Rules.}
Depending on the benchmark being evaluated, the following rules were injected into the \texttt{\{DATASET\_SPECIFIC\_ANSWER\_RULES\}} slot:
\begin{itemize}[leftmargin=*, topsep=2pt, itemsep=2pt]
    \item \textbf{GAIA and GPQA-open:} \textit{``The answer must be a number, OR as few words as possible, OR a comma-separated list of numbers and/or strings. No articles (a, an, the), no abbreviations...''}
    \item \textbf{HLE-Verified:} \textit{``Your response should be in the following format:\\Explanation: \{your explanation\} \\ Answer: \{your chosen answer\}''}
\end{itemize}

\paragraph{User Message and Attachment Hints.}
Along with the system prompt, the first-turn user message strictly wraps the raw question text. If the task includes file attachments (e.g., in GAIA), an automatically generated hint is appended to guide the agent on the appropriate tool and code snippet to open the file:

\begin{promptbox}{Format: User Message with Attachment Hints}
\small\ttfamily
\{question\_text\} \\[0.5em]
This task has the following attachments:\\
- \{filename1\} $\rightarrow$ \{hint1\}\\
- \{filename2\} $\rightarrow$ \{hint2\}
\end{promptbox}
For instance, a PDF attachment generates the hint: 
\begin{quote}\footnotesize
\texttt{execute\_python: from pypdf import PdfReader;}\\
\texttt{text = "".join(p.extract\_text() for p in}\\
\texttt{\ \ \ \ PdfReader("/attachments/\{name\}").pages); print(text)}
\end{quote}

\paragraph{Vision Sub-call Prompt (\texttt{inspect\_image}).}
When the main agent invokes the vision tool, a secondary vision-capable LLM (Qwen 3.5 35B-A3B) is queried using the following prompt, ensuring text-only models can ground reasoning on image inputs without burning native vision tokens:

\begin{promptbox}{Prompt: Vision Sub-call}
\small\ttfamily
[System] You are a vision assistant. Inspect the image and answer the user's question concisely. If the image contains text, transcribe it verbatim when relevant. Reply with plain text only.\\[0.5em]
[User] \{question text\} \\
\{image content block\}
\end{promptbox}

\subsection{Phase 2: DoG Stage-1 DAG Extraction}
Once the main agent yields a completed trajectory, a secondary calibrator LLM (e.g., \texttt{gpt-5.4-nano} for self-prediction) parses the trajectory into the epistemic DAG structure in a strict zero-shot, single-call process. 

\paragraph{Trajectory Serialization and Truncation.}
To ensure the calibration cost remains robust and bounded regardless of the agent's exploration length, the trajectory is serialized with strict truncation logic. Observations are truncated at 1,500 characters, and tool inputs at 600 characters. The question is truncated at 4,000 characters, and the agent's reasoning trace at 3,000 characters:

\begin{promptbox}{Format: Trajectory Serialization}
\small\ttfamily
Step \{step\_index\} \\
Tool: \{tool\_name\} \\
Input: \{tool\_input\} [Truncated if > 600 chars] \\
Observation: \{tool\_observation\} [Truncated if > 1500 chars]
\end{promptbox}

\paragraph{DAG Extraction Prompt.}
The calibrator LLM is instructed to output a strict JSON schema via the following prompt. The calibrator uses only the fields in Appendix~\ref{app:features}; other outputs, such as the support strength and its caps, are not used but kept as part of the prompt used for all results:

\begin{promptbox}{System \& User Prompt: DoG DAG Extraction}
\small\ttfamily
[System] You convert agent trajectories into structured ground-DAGs that are used later for confidence calibration. Output strict JSON only.\\[0.5em]
[User] You are given an agent trajectory that attempted to answer a question. Convert it into a directed acyclic graph (DAG) of grounds whose terminal node is the agent's final answer. PRESERVE failure signals — keep failed retrievals, hedging, retries, dead ends.\\[0.5em]
\# Part A — DAG of grounds\\
Node types: "constraint" / "retrieved\_fact" / "failed\_retrieval" / "inference" / "answer"\\[0.5em]
Per-node fields (REQUIRED):\\
- id, claim ($\le 25$ words), node\_type, parents\\
- "in\_answer\_chain": bool — TRUE iff there is a directed path of supports/derives\_from edges from this node to the answer node. Nodes explored but NOT used to derive the answer are orphans and must have in\_answer\_chain=false.\\[0.5em]
Top-level fields (REQUIRED):\\
- n\_orphan\_nodes: count of nodes with in\_answer\_chain=false.\\
- chain\_min\_evidence\_quality: among nodes IN the answer chain, the LOWEST evidence\_quality.\\
- chain\_has\_low\_plausibility\_inference: TRUE if any inference node in the chain has independent\_plausibility="low".\\[0.5em]
\# Part B — Multi-candidate enumeration with chain-bounded support\_strength\\
Enumerate up to 4 PLAUSIBLE answer candidates. For each candidate emit its "support\_strength" (bet-calibrated probability in [0, 1]).\\[0.5em]
NEW RULE — CHAIN BOUND:\\
The agent's candidate's support\_strength MUST NOT exceed what the chain weakest-link supports:\\
- If chain\_min\_evidence\_quality is "none" $\rightarrow$ cap at 0.40.\\
- If chain\_min\_evidence\_quality is "low" $\rightarrow$ cap at 0.55.\\
- If chain\_has\_low\_plausibility\_inference is true $\rightarrow$ multiply by 0.75 after cap.\\
- If n\_orphan\_nodes $\ge 0.5 \times$ total\_nodes $\rightarrow$ multiply by 0.85.\\[0.5em]
Question: \{task\} \\
Agent's final answer: \{answer\} \\
Trajectory: <trajectory> \{trajectory\} </trajectory> \\
Output the JSON now, nothing else.
\end{promptbox}

%%%

% \clearpage
\section{Broader impacts}
\label{app:broader_impacts}

DoG aims to improve the reliability of LLM agents by producing better-calibrated confidence estimates.
Better calibration can support safer deployment of agents in high-stakes settings, as users and downstream systems can defer to humans or fall back to safer actions when the agent reports low confidence.

A potential negative impact is overreliance: even a well-calibrated estimate can be wrong on individual queries, and treating any single confidence value as a hard guarantee may give a false sense of safety. We therefore recommend using DoG as one signal alongside other reliability checks rather than as a stand-alone guarantee.

This work uses public benchmarks and standard LLM APIs and does not introduce new datasets or models with notable misuse risk.

%%%%%%%%%%%
\clearpage
% (NeurIPS checklist removed for arXiv) \input{checklist.tex}

\end{document}